%% file: RCD_arXiv.tex
\RequirePackage{fix-cm}
\documentclass[11pt]{article}
\usepackage[preprint]{acl}
\usepackage{times,latexsym}
\usepackage[T1]{fontenc}
\usepackage[utf8]{inputenc}
\usepackage{microtype,inconsolata}

\input{math_commands.tex}

\usepackage{float}

\usepackage{amsmath,amsfonts,amssymb}
\usepackage{amsthm}
\usepackage{array}
\usepackage{booktabs}
\usepackage{multirow}
\usepackage{enumitem}
\usepackage{graphicx}
\usepackage{placeins}
\usepackage{nicefrac}
\usepackage{algorithm}
\usepackage{algorithmic}
\usepackage{xcolor}
\usepackage[normalem]{ulem}
\definecolor{examplesource}{HTML}{285F8F}
\definecolor{exampledonor}{HTML}{995719}
\definecolor{exampletarget}{HTML}{286A52}

\renewcommand{\eqref}[1]{\textup{(\ref{#1})}}

\newcommand{\methodcite}[2]{#1~\citep{#2}}
\newcommand{\result}[2]{#1 \(\pm\) #2}
\newcommand{\bestvalue}[1]{{\bfseries #1}}
\newcommand{\bestresult}[2]{{\bfseries #1 \(\boldsymbol{\pm}\) #2}}

\theoremstyle{definition}
\newtheorem{assumption}{Assumption}
\newtheorem{definition}{Definition}
\theoremstyle{plain}
\newtheorem{theorem}{Theorem}
\newtheorem{lemma}{Lemma}

\title{Distilling Model-Inherent Reasoning Circuit for Large Language Models}

\author{Wenshui Luo \\
Shanghai Jiao Tong University\\
\texttt{randylo@sjtu.edu.cn} \\
\And
Jialiang Tang \\
{Nanyang Technological University,}\\
{Nanjing University of Science and Technology} \\
\texttt{tangjialiang@njust.edu.cn} \\
\AND
Jie Yang \\
Shanghai Jiao Tong University \\
\texttt{jieyang@sjtu.edu.cn} \\
\And
Qi Tian \\
Guangdong Laboratory of \\
Artificial Intelligence and \\
Digital Economy (SZ) \\
\texttt{tian.qi1@huawei.com} \\
\And
Chen Gong \\
Shanghai Jiao Tong University \\
\texttt{chen.gong@sjtu.edu.cn} \\
}

\hypersetup{
  pdftitle={Distilling Model-Inherent Reasoning Circuit for Large Language Models},
  pdfauthor={Wenshui Luo, Jialiang Tang, Jie Yang, Qi Tian, Chen Gong}
}

\begin{document}

\maketitle

\begin{abstract}
Knowledge distillation (KD) is widely adopted to compress large language models (LLMs) by transferring knowledge from a large teacher model to a compact student model. Existing KD methods typically align the output distributions of the two models. 
However, output matching alone cannot explicitly transfer teacher's reasoning capability realized through internal computations. 
Therefore, we propose Reasoning Circuit Distillation (RCD), which discovers model-inherent reasoning circuits of teacher and student and aligns their predictive effects. 
Specifically, RCD characterizes the reasoning pattern inside a model as a critical circuit, \textit{i.e.}, a sparse computational graph formed by edges between MLP and attention modules.
Although the circuits for teacher and student are structurally different, the two circuits can still be aligned in predictive effects to support similar reasoning capabilities.
To this end, we use the variations in model predictions caused by weakening a circuit to represent the overall contribution of this circuit to reasoning. RCD thus aligns these variations to encourage consistency in predictive effects between the two circuits.
Experiments on mathematical reasoning and code generation show that RCD consistently outperforms state-of-the-art KD methods using output-level alignment.
\end{abstract}

\section{Introduction}

Scaling the number of parameters and the volume of training data has substantially improved the capabilities of Large Language Models (LLMs) on complex tasks~\citep{scaling_law_llm}. However, the increasing number of parameters makes LLMs difficult to deploy in scenarios with limited computational resources. Therefore, Knowledge Distillation (KD)~\citep{knowledge_distillation_hinton} is now widely adopted for LLM compression~\citep{DistiLLM_v2, ResidualKD}, which transfers knowledge from the original LLM (teacher model) to a smaller model~(student model), aiming to preserve teacher's capabilities at a lower computational cost.

Recently, several KD methods have been proposed to shrink the capability gap between teacher model and student model~\citep{capacity_gap_paper_2023_ACL, capacity_gap_paper_2,capacity_gap_paper_1}. They often attempt to align the output distributions or the intermediate representations of the two models. 
For output-level alignment, \mbox{DistiLLM-2}~\citep{DistiLLM_v2} and ABKD~\citep{ABKD} encourage the student to match the teacher’s probability distribution over possible next tokens.
For intermediate representation-level alignment, DistilBERT~\citep{sanh2019distilbert} and Span Representation Alignment~\citep{dao-etal-2026-sra} match the final-layer representations of tokens and text spans, respectively, between teacher and student.
However, both types of methods focus on superficial alignment in outputs. As they neither explicitly characterize nor harness the internal computations through which the reasoning capability is realized, student may not fully acquire the reasoning capability carried by teacher's intrinsic computations.

\begin{figure}[!t]
    \centering
    \includegraphics[trim=0 0 1248bp 0,clip,width=0.82\linewidth]{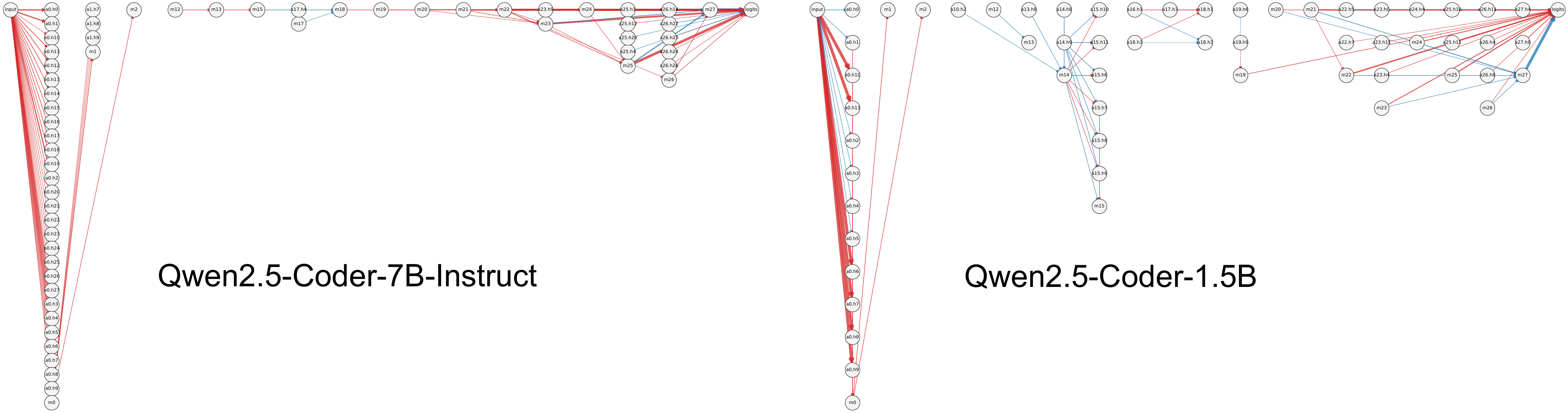}
    \par\smallskip
    \includegraphics[trim=1248bp 0 0 0,clip,width=0.82\linewidth]{fig/qwen2.5_coder_T_and_S_reasoning_circuits.pdf}
    \caption{Reasoning circuits of two Qwen2.5-Coder models, each containing the 80 most critical edges for the code generation task. The blue and red edges indicate positive effects and negative effects, respectively, while thicker edges indicate greater significance. The sparser 7B circuit (top panel) suggests less intermediate computation than its 1.5B counterpart (bottom panel).}
    \label{fig: example_reasoning_circuits}
\end{figure}

Therefore, in this paper, we attempt to use the circuit-level reasoning patterns~\citep{finding_transformer_circuits} (\textit{a.k.a.} reasoning circuits) to characterize the reasoning capabilities of LLMs. Here, a circuit is a sparse computational graph consisting of critical edges among model components, such as attention heads and MLP blocks.
We find that teacher and student have learnt distinct circuit-level reasoning patterns before distillation, which is also supported by prior studies on mechanistic interpretability~\citep{Distilled_circuits, DistinctICL}. For example, Fig.~\ref{fig: example_reasoning_circuits} illustrates the circuits containing 80 most critical edges of Qwen2.5-Coder-7B-Instruct (teacher) and Qwen2.5-Coder-1.5B (student) for code generation. We can see that the student's circuit involves more attention heads in the intermediate layers, whereas the teacher's circuit exhibits a greater concentration of attention heads in the early layers.
Although the reasoning circuits for teacher and student are structurally different, they can still be aligned to support the same mechanism~\citep{makou2026many}, suggesting that student has the ability to acquire the teacher's reasoning capability through its own circuit.
However, direct matching of individual components across circuits may not achieve such high-level alignment in capabilities~\citep{Circuit_Distillation}. This is because multiple components in the circuit of a model jointly shape its reasoning capability, and local representational alignment of components may overlook their global effect on predictions and limit the capability improvement of student model.

Motivated by the above observations, we propose model-inherent Reasoning Circuit Distillation~(RCD). It transfers teacher's reasoning capability carried in its reasoning circuit to student by aligning the predictive effects of their circuits, which reduces the capability gap between them.
Specifically, the reasoning circuits for both teacher and student are identified via Edge Attribution Patching with Integrated Gradients (EAP-IG)~\citep{EAP_IG_faithfulness}, which estimates an attribution score for each edge to quantify its influence on model predictions for a given task.
After circuit discovery, we aim to align the reasoning capabilities supported by the two circuits. 
To this end, we characterize the contribution of each circuit to reasoning by its predictive effect, which is measured as the logit variations induced by uniformly scaling down edge activations in this circuit (referred to as circuit attenuation).
By aligning these predictive effects, RCD encourages the student's circuit to play a role in reasoning similar to that of the teacher's circuit, thereby facilitating the acquisition of teacher's reasoning capability through the student's own circuit.
Compared with output-level KD methods, RCD explicitly leverages model-inherent computations in distillation, which ensures effective reasoning transfer from teacher to student.

Empirically, RCD can be integrated into many existing KD methods to improve their performance on various tasks. Extensive experiments on mathematical reasoning and code generation demonstrate the superiority of our method over the state-of-the-art KD methods based on output-level alignment.

\section{Related Work}

We briefly review related works on mechanistic interpretability of LLMs and knowledge distillation.

\subsection{Mechanistic Interpretability of LLMs}

Mechanistic interpretability explains model behavior through the computations that causally produce it~\citep{zhang-etal-2026-locate}. 
To discover interpretable circuits, Automatic Circuit DisCovery~(ACDC) greedily removes edges with small activation-patching effects~\citep{ADC}, while Edge Attribution Patching (EAP) uses a first-order approximation to score all edges efficiently~\citep{Attrubution_patching}.
EAP-IG further integrates gradients along the counterfactual-to-clean path to reduce endpoint approximation error and recover more faithful circuits~\citep{EAP_IG_faithfulness}. It has been shown that a discovered circuit remains conditional on the model, task metric, and intervention~\citep{Activation_patching}, and different circuits may support the same mechanism~\cite{makou2026many}. This has implications for knowledge distillation: a student may reproduce the behavior of the teacher model via its own reasoning circuit~\citep{Distilled_circuits}. We therefore discover a model-inherent circuit for each model and align the predictive effects of the two circuits to facilitate effective transfer of reasoning capabilities from teacher to student.

\subsection{Knowledge Distillation}

Traditional Knowledge Distillation (KD) transfers knowledge from a teacher model to a student model by matching their output distributions~\citep{DKD}, intermediate representations~\citep{ReviewKD}, or feature relations~\citep{FGD}. 
For LLMs, KD enables substantially smaller models to acquire strong reasoning capabilities from powerful teachers, as shown by the models distilled from DeepSeek-R1~\citep{DeepSeek_R1}.
Representative KD methods for LLMs include Generalized Knowledge Distillation (GKD)~\citep{GKD}, which trains the student on self-generated sequences, and \mbox{DistiLLM-2}~\citep{DistiLLM_v2}, which contrasts teacher- and student-generated outputs in an on-policy objective. However, they often focus on output-level alignment.
Beyond output-level distillation, Causal Distillation transfers causally relevant internal information~\citep{Causal_Distillation_baseline}, and Circuit Distillation matches functionally corresponding components (\textit{i.e.}, MLP and attention modules) and aligns their representations~\citep{Circuit_Distillation}. However, a model's reasoning capability depends on the joint contribution of multiple components. Matching their representations individually may therefore overlook the overall effect of the circuit on predictions. In this paper, we instead match the predictive effects of model-inherent circuits to facilitate high-level alignment in reasoning capabilities between teacher and student.

\section{Problem Definition}

In this paper, we study Knowledge Distillation (KD) from a large teacher model $\mathcal{F}_{\mathrm T}(\cdot;\boldsymbol{\theta}_{\mathrm T})$ parameterized by $\boldsymbol{\theta}_{\mathrm T}$ to a compact student model $\mathcal{F}_{\mathrm S}(\cdot;\boldsymbol{\theta}_{\mathrm S})$ parameterized by $\boldsymbol{\theta}_{\mathrm S}$, with the goal of shrinking their capability gap~\citep{DistiLLM_v2}.
Here, the student is a pre-trained LLM with basic reasoning capabilities.
We consider two logic-intensive tasks, \textit{i.e.}, mathematical reasoning and code generation. We use $M\in\{\mathrm T,\mathrm S\}$ to index the two models. Let $\mathcal{D}=\{(x^i,y^i)\}_{i=1}^{N}$ denote the distillation data, where $x^i$ is the prompt for the $i$-th example and $y^i=(y_1^i,\ldots,y_{T_i}^i)$ is the corresponding response of length $T_i$. We use $X^i=(x^i,y^i)$ to denote the $i$-th example and the random variable $X$ to denote a generic task example. Moreover, we use $\mathbf{E}_M(X)\in \mathbb{R}^{|X|\times d_{M}}$ to denote the input embedding of $X$, where $|X|$ is the sequence length and $d_{M}$ is the embedding dimension of $\mathcal{F}_M$. Given the prompt $x^i$ and a response prefix $y_{<t}^i$, the next-token distributions of $\mathcal{F}_{\mathrm T}$ and $\mathcal{F}_{\mathrm S}$ over a shared vocabulary $\mathcal{V}$ are $p_t^i(v) = p_{\mathrm T}(v\mid x^i,y_{<t}^i)$ and $q_{\boldsymbol{\theta}_{\mathrm S},t}^i(v) = p_{\mathrm S}(v\mid x^i,y_{<t}^i),\,\forall\,v\in\mathcal{V}$, respectively.

The naive method~\citep{knowledge_distillation_hinton} for KD minimizes the forward Kullback--Leibler (KL) divergence between the prediction distributions of $\mathcal{F}_{\mathrm T}$ and $\mathcal{F}_{\mathrm S}$. The loss function is given by
\begin{equation}
    \begin{gathered}
        \mathcal{L}_{\mathrm{KD}}(\boldsymbol{\theta}_{\mathrm S}) = \frac{1}{N}\sum_{i=1}^{N}\frac{1}{T_i}\sum_{t=1}^{T_i} D_{\mathrm{KL}}\!\left(p_t^i\middle\|q_{\boldsymbol{\theta}_{\mathrm S},t}^i\right), \\
        \text{where}\; D_{\mathrm{KL}}(p\|q) = \sum_{v\in\mathcal{V}}p(v)\log\frac{p(v)}{q(v)}.
    \end{gathered}
    \label{eq:naive_kd_loss}
\end{equation}
In practice, some advanced loss functions can be adopted for effective knowledge distillation, such as the $\alpha$-$\beta$-divergence proposed in ABKD~\citep{ABKD} and the mixture of the skew KL divergence and the skew reverse KL divergence leveraged in \mbox{DistiLLM-2}~\citep{DistiLLM_v2}. 

\section{Method}

Existing KD methods primarily transfer knowledge by matching the output distributions of $\mathcal{F}_{\mathrm T}$ and $\mathcal{F}_{\mathrm S}$, without explicitly characterizing the internal computations underlying their reasoning.
In view of this, we propose to characterize the reasoning capability of a model via its reasoning circuit, which is formed by edges between Transformer components (\textit{e.g.}, attention heads and MLP blocks).
We find that the circuits for teacher and student may be structurally different, as shown in Fig.~\ref{fig: example_reasoning_circuits} and Appendix~\ref{sec:comparisons_of_circuits_for_distinct_models}. 
Prior studies on mechanistic interpretability also support this claim~\citep{Distilled_circuits, DistinctICL}.
Although structurally different, the two circuits can still be aligned to support the same mechanism~\citep{makou2026many}, suggesting that student has the ability to acquire the teacher's reasoning capability through its own circuit.
However, direct matching of individual components across circuits, as in Circuit Distillation~\citep{Circuit_Distillation}, may not achieve such capability-level alignment. The reason is that multiple components in the circuit of a model jointly shape its reasoning capability, and local component-level alignment may overlook their collective influence on model predictions and limit the capability improvement of student model.

To facilitate high-level alignment in reasoning capabilities between teacher and student, we propose Reasoning Circuit Distillation (RCD). RCD aligns the predictive effects induced by the reasoning circuits of $\mathcal{F}_{\mathrm T}$ and $\mathcal{F}_{\mathrm S}$. Specifically, in Section~\ref{sec:circuit_discovery}, we independently discover reasoning circuits for $\mathcal{F}_{\mathrm T}$ and $\mathcal{F}_{\mathrm S}$ by identifying critical computational edges for different transitions in Chain of Thought (CoT) reasoning. In Section~\ref{sec:effect_alignment}, we distill the effects of these model-inherent circuits on predictions at informative response positions.

\subsection{Model-Inherent Reasoning Circuit Discovery}
\label{sec:circuit_discovery}

Since the computation in LLMs is distributed across Transformer edges, we first identify a reasoning circuit for each model. We represent each model $\mathcal{F}_M$ as a directed graph $\mathcal{G}_M=(\mathcal{N}_M,\mathcal{E}_M)$, where the nodes in set $\mathcal{N}_M$ are components such as attention heads and MLP blocks and the edges in set $\mathcal{E}_M$ transmit activations between them. The total number of edges in $\mathcal{G}_M$ is $E_M=|\mathcal{E}_M|$. Let $X$ be a task example and $X^{\mathrm{cf}}$ be a counterfactual example sampled independently from a given dataset $\mathcal{P}$, which is disjoint from $\mathcal{D}$.
We use the log-likelihood
$\operatorname{LL}_M(X) =
{\tfrac{1}{|\mathcal{T}(X)|}\sum_{t\in\mathcal{T}(X)}\log p_M(y_t\mid X_{<t})}$
as the objective in circuit discovery, where $\mathcal{T}(X)$ denotes the index set for response tokens.

In the following, we adopt Edge Attribution Patching with Integrated Gradients (EAP-IG)~\citep{EAP_IG_faithfulness} to identify the reasoning circuit for a given task. Here, the original patching method applies causal interventions to edge activations and attributes the resulting changes in task predictions to individual edges. For an edge $e=(u_e,v_e)$ with source node $u_e$ and target node $v_e$ and an example $X$, let $\mathbf{Z}^{\mathrm{out}}_{M,u_e}(X)\!\in\! \mathbb{R}^{|X|\times d_{M}}$ be the source activation of $e$. The ground-truth attribution score of $e\in \mathcal{E}_M$ defined by intervention~is 
\begin{equation}
    \begin{aligned}
    s_{M,e}:=&\mathbb{E}_{X,X^{\mathrm{cf}}}[\operatorname{LL}_{M}(X) \\ 
    &-\operatorname{LL}_{M}(X;\operatorname{do}(e\leftarrow\!\mathbf{Z}^{\mathrm{out}}_{M,u_e}(X^{\mathrm{cf}})))],
    \end{aligned}
    \label{eq:eap_score}
\end{equation}
where $\operatorname{do}(\cdot)$ denotes an intervention (\textit{a.k.a.} patching) that replaces the edge activation with its counterfactual value~\citep{Attrubution_patching}. Since it is computationally prohibitive to calculate $s_{M,e}$ for all edges in an LLM, EAP-IG approximates it by interpolating between the two input embeddings as $\mathbf{E}^{(\alpha)}_M(X,X^{\mathrm{cf}})=(1-\alpha)\mathbf{E}_M(X^{\mathrm{cf}})+\alpha\mathbf{E}_M(X)$ for $\alpha\!\in\! [0,1]$. It then calculates estimated scores with this shared input. Given $n$ pairs of examples $\{(X_i,X_i^{\mathrm{cf}})\}_{i=1}^n$ and, for each pair, $m$ interpolation points $\{\mathbf{E}^{(j/m)}_M(X_i,X_i^{\mathrm{cf}})\}_{j=1}^m$, the estimated score for $e\in\mathcal{E}_M$ (denoted as $\widehat{s}_{M,e}$) is given by
\begin{equation}
    \thinmuskip=1mu \medmuskip=2mu \thickmuskip=2mu
    \widehat{s}_{M,e} = \frac{1}{nm}\!
    \sum_{i=1}^{n}\!\sum_{j=1}^{m}
    \bigl\langle
        \mathbf{D}_{M,e}^{i},
        \nabla_{\mathbf{Z}^{\mathrm{in}}_{M,v_e}}\mkern-7mu\operatorname{LL}_{M,i}^{(j/m)}
    \bigr\rangle_{\mathrm{F}},
    \label{eq:eap_ig_score}
\end{equation}
where $\mathbf{D}_{M,e}^{i}\in\mathbb{R}^{|X_i|\times d_M}$ is the activation difference $\mathbf{Z}^{\mathrm{out}}_{M,u_e}(X_i)-\mathbf{Z}^{\mathrm{out}}_{M,u_e}(X_i^{\mathrm{cf}})$, $\operatorname{LL}_{M,i}^{(\alpha)}$ is the log-likelihood for input embedding $\mathbf{E}^{(\alpha)}_M(X_i,X_i^{\mathrm{cf}})$, and $\mathbf{Z}^{\mathrm{in}}_{M,v_e}$ is the input of node $v_e$. Moreover, the Frobenius inner product $\langle\cdot,\cdot\rangle_\mathrm{F}$ sums the products of corresponding entries in the two matrices. Based on the scores, we can construct a circuit with $K_{\mathrm{eg}}$ edges by selecting the edges with the largest $|\widehat{s}_{M,e}|$.

However, scoring edges over the entire response may overlook edges that are critical to specific reasoning transitions. Prior mechanistic studies indicate that different stages of information processing can rely on different Transformer components. In particular, early MLP blocks and attention heads primarily enrich and propagate relevant information, while some later induction heads directly promote output tokens~\citep{CoT_multiple_heads,geva-etal-2023-dissecting,IOI_task}. Motivated by these findings, we extend the above circuit discovery procedure to account for three transitions within the reasoning process of each task example. We refer to these transitions as modes and denote the set of modes by $\mathcal{R}=\{\text{prompt-to-reasoning},\allowbreak\text{step-to-next-step},\allowbreak\text{reasoning-to-answer}\}$. 

In the ``prompt-to-reasoning'' mode, the prompt and reasoning trace serve as the source token span and the target token span, respectively. Under the same source-to-target convention, ``step-to-next-step'' takes an intermediate reasoning step as its source span and the immediately following step as the target span, whereas ``reasoning-to-answer'' takes the complete reasoning~trace as the source span and the final answer as the corresponding target span. To identify the edges that causally transmit information from the source span to the target span, the EAP-IG method is applied separately to each mode. For a given mode, the intervention $\operatorname{do}(\cdot)$ replaces the edge activations at the tokens in the source span of $X$ with the corresponding activations from a length-matched span in $X^{\mathrm{cf}}$, and $\operatorname{LL}_M(X)$ is evaluated only over the tokens in the target span. This mode-specific attribution characterizes the roles of edges in reasoning initiation, stepwise progression, and answer formation, as illustrated by a practical example in Appendix~\ref{sec:algorithm_description}.

Consequently, for a specific mode $r$, we use $s_{M,e}^r$ and $\widehat{s}_{M,e}^r$ to represent the ground-truth attribution score and the score estimated via Eq.~\eqref{eq:eap_ig_score}, respectively. The circuit $\widehat{C}_{M}^r$ for mode $r$ is then derived by selecting $K_{\mathrm{eg}}$ edges in $\mathcal{E}_M$ with the largest $|\widehat{s}_{M,e}^r|$, and the circuit leveraged for distillation below is the union of $\widehat{C}_M^{r}$ over all $r\in\mathcal{R}$. Although the discovered circuit for each mode contains exactly $K_{\mathrm{eg}}$ edges, the overlaps among these circuits may differ across models. Consequently, the independently discovered union circuits $\widehat{C}_{\mathrm T}$ and $\widehat{C}_{\mathrm S}$ may contain different numbers and types of edges.

After circuit discovery, we further characterize the functional sufficiency of the circuit relative to the intact LLM via the faithfulness metric~\citep{Stability_circuits}. For a circuit $C$, we retain the edges in $C$ and patch every edge outside $C$ with its activation from $X^{\mathrm{cf}}$, which yields the population log-likelihood $\overline{\operatorname{LL}}_M(C):=\mathbb{E}_{X}[\operatorname{LL}_M(X;C)]$. The faithfulness of $C$ is then defined as
\begin{equation}
    \operatorname{Faith}_M(C)
    = \frac{
        \overline{\operatorname{LL}}_M(C)
        -\overline{\operatorname{LL}}_M(\varnothing)
    }{
        \overline{\operatorname{LL}}_M(\mathcal{E}_M)
        -\overline{\operatorname{LL}}_M(\varnothing)
    }.
    \label{eq:circuit_faithfulness}
\end{equation}
Therefore, $C\!=\!\varnothing$ and $C\!=\!\mathcal{E}_M$ correspond to the model with every edge patched and the intact model, respectively. The faithfulness metric is then used to measure the functional sufficiency of a reasoning circuit for a given task.

\begin{table*}[!t]
    \centering

    \fontsize{8.5}{10.2}\selectfont
    \setlength{\tabcolsep}{1pt}
    \begin{tabular*}{\textwidth}{@{\extracolsep{\fill}}l*{6}{c}@{}}
        \toprule
        \multirow{1.5}{*}{\textbf{Method}} & \multicolumn{3}{c}{\shortstack{\textbf{Qwen2-Math-7B-Instruct}\\ \textbf{$\boldsymbol{\rightarrow}$ Qwen2-Math-1.5B}}}
        & \multicolumn{3}{c}{\shortstack{\textbf{Qwen2.5-Math-7B-Instruct}\\ \textbf{$\boldsymbol{\rightarrow}$ Qwen2.5-Math-1.5B}}} \\
        \cmidrule(lr){2-4}\cmidrule(lr){5-7}
        & \textbf{GSM8K} & \textbf{MATH} & \textbf{Avg.} & \textbf{GSM8K} & \textbf{MATH} & \textbf{Avg.} \\
        \midrule
        $\mathcal{F}_{\mathrm T}$ & 87.95 & 70.70 & 79.32 & 94.47 & 77.66 & 86.06 \\
        $\mathcal{F}_{\mathrm S}$ & 31.69 & 20.48 & 26.09 & 36.69 & 31.74 & 34.21 \\
        SFT & 78.17 & 45.38 & 61.77 & 80.67 & 48.14 & 64.40 \\
        \midrule
        \methodcite{Naive KD}{knowledge_distillation_hinton} & \result{62.98}{4.75} & \result{36.14}{2.33} & \result{49.56}{3.38} & \result{77.33}{2.79} & \result{58.02}{4.32} & \result{67.68}{3.50} \\
        \methodcite{SeqKD}{kim-rush-2016-sequence} & \result{75.84}{0.50} & \result{46.07}{0.40} & \result{60.96}{0.06} & \result{84.54}{0.69} & \result{69.17}{0.19} & \result{76.85}{0.36} \\
        \methodcite{ABKD}{ABKD} & \result{76.57}{0.53} & \result{53.74}{1.07} & \result{65.16}{0.80} & \result{84.28}{0.39} & \result{69.51}{0.48} & \result{76.90}{0.06} \\
        \methodcite{ResidualKD}{ResidualKD} & \result{74.68}{0.99} & \result{40.11}{3.25} & \result{57.39}{1.15} & \result{75.79}{0.27} & \result{45.31}{1.40} & \result{60.55}{0.64} \\
        \methodcite{Causal Distillation}{Causal_Distillation_baseline} & \result{69.90}{0.40} & \result{42.30}{0.95} & \result{56.10}{0.67} & \result{82.74}{1.77} & \result{66.16}{1.03} & \result{74.45}{1.35} \\
        \methodcite{Circuit Distillation}{Circuit_Distillation} & \result{57.75}{3.41} & \result{29.77}{3.39} & \result{43.76}{3.21} & \result{68.46}{3.07} & \result{50.61}{1.43} & \result{59.54}{2.24} \\
        \methodcite{CSM}{CSM} & \result{68.39}{0.65} & \result{43.04}{1.45} & \result{55.71}{1.04} & \result{79.91}{2.22} & \result{63.90}{1.34} & \result{71.90}{1.65} \\
        \methodcite{AMiD}{AMiD} & \result{75.79}{0.23} & \bestresult{54.55}{0.95} & \result{65.17}{0.55} & \result{82.29}{0.76} & \result{68.57}{0.28} & \result{75.43}{0.46} \\
        \methodcite{ULD}{ULD_baseline} & \result{78.09}{0.61} & \result{47.88}{0.11} & \result{62.98}{0.26} & \result{79.81}{0.50} & \result{52.67}{0.45} & \result{66.24}{0.38} \\
        \midrule
        Naive KD + RCD & \result{69.14}{0.65} & \result{41.98}{0.37} & \result{55.56}{0.94} & \result{83.17}{0.40} & \result{67.80}{0.60} & \result{75.48}{0.48} \\
        ABKD + RCD & \bestresult{78.51}{1.13} & \result{54.14}{0.40} & \bestresult{66.32}{0.36} & \bestresult{84.99}{0.69} & \bestresult{69.52}{0.44} & \bestresult{77.26}{0.33} \\
        \bottomrule
    \end{tabular*}
    \caption{Comparison of pass@1 accuracy (\%) for mathematical reasoning task. Results are reported as mean $\pm$ std over three independent trials, and the best KD result in each column is shown in \textbf{bold}.}
    \label{tab:math_main_results}
\end{table*}

\subsection{Reasoning Circuit Distillation}
\label{sec:effect_alignment}

Given the reasoning circuits discovered for teacher and student, RCD aims to transfer the teacher's reasoning capability through the student's own circuit. 
The intuition is that all the components in a circuit jointly support reasoning through the activations they transmit along edges. By jointly attenuating these activations, we can assess the overall contribution of this circuit to reasoning in terms of the resulting logit variation (\textit{a.k.a.} predictive effect). Matching these effects across circuits can thus facilitate capability alignment between teacher and student.
To this end, RCD comprises three steps: obtaining predictions from $\mathcal{F}_{\mathrm T}$ and $\mathcal{F}_{\mathrm S}$, calculating logit variations induced by circuit attenuation, and aligning the variations at informative tokens. 

To formalize circuit attenuation, we denote by $\boldsymbol{z}_{M,t}(C;X^i,\rho)\in\mathbb{R}^{|\mathcal{V}|}$ the logit vector of $\mathcal{F}_M$ over $\mathcal{V}$ at response position $t$ when the activation transmitted by every edge in $C$ is scaled by $1-\rho$.
That is to say, for an input $X^i$ and a circuit $C$, we apply the intervention $\operatorname{do}\!\left(e\leftarrow(1-\rho)\mathbf{Z}^{\mathrm{out}}_{M,u_e}(X^i)\right)$ simultaneously to all edges $e\in C$.
Here, $\rho\in[0,1]$ is a hyperparameter that controls the degree of attenuation. 
The predictive effect of the discovered reasoning circuit $\widehat{C}_M$ at position $t$ is defined as
\begin{equation}
    \begin{aligned}
        &\boldsymbol{\Delta}_{M,t}(\widehat C_M;X^i,\rho) = \boldsymbol{z}_{M,t}(\varnothing;X^i,\rho) \\
        &\quad {}-\boldsymbol{z}_{M,t}(\widehat C_M;X^i,\rho),\quad \forall\, M\in \{\mathrm{T},\mathrm{S}\}.
    \end{aligned}
    \label{eq:discovered_circuit_effect}
\end{equation}
This logit variation quantifies the joint contribution of all the edges in $\widehat C_M$ to next-token prediction.

Next, it remains to determine the response positions $t$ for effect alignment. It has been found that response tokens with high predictive entropy are particularly informative because they are critical forks that can steer the model toward different reasoning paths~\citep{beyond_the_80_20_rule}. Therefore, aligning the predictive effects at these tokens facilitates reasoning transfer at critical decision points. Accordingly, we perform effect alignment at tokens with the largest predictive entropy. Given a mini-batch $\mathcal B=\{X^i\}_{i=1}^{|\mathcal{B}|}\subset\mathcal D$ and the token budget $K_H$, we define the entropy at position $t$ for the $i$-th example as $H_{t}^i=-\sum_{v\in\mathcal{V}}p_t^i(v)\log p_t^i(v)$. Then, we allocate this budget across responses in proportion to their lengths, and the selected set for $X^i$ is denoted by $\mathcal{H}^i$. Subsequently, we align the predictive effects of the two model-inherent circuits $\widehat C_{\mathrm T}$ and $\widehat C_{\mathrm S}$ by using
\begin{equation}
    \begin{aligned}    
    &\mathcal{L}_{\mathrm{RCD}}(\boldsymbol{\theta}_{\mathrm S};\rho) = \frac{1}{|\mathcal B|} \sum_{X^i\in \mathcal{B}} \frac{1}{|\mathcal{H}^i|} \sum_{t\in\mathcal{H}^i}  \\
        &\!\left\| \operatorname{sg}\!\left(\!\boldsymbol{\Delta}_{\mathrm{T},t}(\widehat C_{\mathrm T};X^i,\!\rho)\right) \!-\!\boldsymbol{\Delta}_{\mathrm{S},t}(\widehat C_{\mathrm S};X^i,\!\rho) \right\|_2, 
    \end{aligned}
    \label{eq:rcd_loss}
\end{equation}
where $\operatorname{sg}(\cdot)$ denotes the stop-gradient operation. In this objective, $\mathcal{F}_{\mathrm T}$ provides a fixed target effect, and only $\boldsymbol{\theta}_{\mathrm S}$ is optimized. 
Compared with output-level alignment, RCD provides additional supervision on how the internal computations of each circuit contribute to model predictions.

Since RCD provides complementary supervision on model-inherent computations, it can be added as an auxiliary loss to any base distillation objective $\mathcal{L}_{\mathrm{base}}(\boldsymbol{\theta}_{\mathrm S})$, such as KL divergence and $\alpha$-$\beta$-divergence~\citep{ABKD}, and the complete training objective is
\begin{equation}
    \mathcal{L}(\boldsymbol{\theta}_{\mathrm S})
    = \mathcal{L}_{\mathrm{base}}(\boldsymbol{\theta}_{\mathrm S})
    +\lambda_{\mathrm{RCD}}\mathcal{L}_{\mathrm{RCD}}(\boldsymbol{\theta}_{\mathrm S};\rho),
    \label{eq:overall_rcd_objective}
\end{equation}
where $\lambda_{\mathrm{RCD}}>0$ controls the strength of alignment between the predictive effects of the two circuits. Due to space limitations, the complete algorithm description is deferred to Appendix~\ref{sec:algorithm_description}.

We also provide theoretical analyses in Appendix~\ref{app:theory_proofs}, where the ground-truth circuit of a model is defined based on the attribution scores obtained via exact single-edge interventions in Eq.~\eqref{eq:eap_score}.
We then prove that under mild conditions, the ground-truth reasoning circuits of teacher and student can be discovered by EAP-IG with high probability.
Moreover, we prove that with high probability, the expected discrepancy between the predictive effects of the two ground-truth reasoning circuits is small when the RCD loss on a held-out alignment set is small and the sample sizes for circuit discovery and effect alignment are sufficiently large.

\section{Experiments}

In this section, we evaluate RCD on mathematical reasoning and code generation tasks, and we also present ablation studies and further analyses.

\subsection{Comparison with Existing KD Methods}

\textbf{Experimental setup.}
Following the experimental setup of \mbox{DistiLLM-2}~\citep{DistiLLM_v2}, for mathematical reasoning, we conduct distillation on 50K randomly selected query--response pairs from MetaMathQA~\citep{MetaMathQA} dataset. We adopt Qwen2-Math-7B-Instruct and Qwen2.5-Math-7B-Instruct as teacher models and Qwen2-Math-1.5B and Qwen2.5-Math-1.5B~\citep{Qwen2.5_math} as student models, respectively. For code generation, we construct training data from the WizardCoder corpus~\citep{Wizardcoder}, which is developed via the Evol-Instruct method~\citep{Evol_Instruct}. We use Qwen2.5-Coder-7B-Instruct and DeepSeek-Coder-6.7B-Instruct as teacher models and Qwen2.5-Coder-1.5B and DeepSeek-Coder-1.3B~\citep{Qwen2.5_coder} as student models, respectively. Additional details regarding the datasets, training configurations, and evaluation procedures are provided in Appendix~\ref{sec:detailed_experimental_setup_appendix}. For the proposed RCD method, to evaluate the effectiveness of RCD in improving reasoning transfer beyond output-level alignment, we adopt the loss function in Naive KD (defined in Eq.~\eqref{eq:naive_kd_loss}) and the loss function in ABKD~\citep{ABKD} as base loss functions.

\begin{table*}[!t]
    \centering

    \fontsize{8.5}{10}\selectfont
    \setlength{\tabcolsep}{1pt}
    \begin{tabular*}{\textwidth}{@{\extracolsep{\fill}}l*{5}{c}@{}}
        \toprule
        \multirow{2.5}{*}{\textbf{Method}} & \multicolumn{5}{c}{\textbf{Qwen2.5-Coder-7B-Instruct $\rightarrow$ Qwen2.5-Coder-1.5B}} \\
        \cmidrule(lr){2-6}
        & \textbf{HumanEval} & \textbf{HumanEval+} & \textbf{MBPP} & \textbf{MBPP+} & \textbf{Avg.} \\
        \midrule
        $\mathcal{F}_{\mathrm T}$ & 91.46 & 84.15 & 82.28 & 71.16 & 82.26 \\
        $\mathcal{F}_{\mathrm S}$ & 40.85 & 33.54 & 71.43 & 60.05 & 51.47 \\
        SFT & 54.88 & 48.17 & 75.93 & 61.38 & 60.09 \\
        \midrule
        \methodcite{Naive KD}{knowledge_distillation_hinton} & \result{53.66}{3.17} & \result{45.93}{2.88} & \result{75.04}{0.77} & \result{63.05}{0.16} & \result{59.42}{1.28} \\
        \methodcite{SeqKD}{kim-rush-2016-sequence} & \result{54.68}{0.70} & \result{47.76}{1.27} & \result{73.10}{1.25} & \result{60.40}{1.36} & \result{58.99}{1.09} \\
        \methodcite{ABKD}{ABKD} & \result{53.46}{1.27} & \result{45.73}{1.22} & \result{74.07}{0.53} & \result{62.87}{0.40} & \result{59.03}{0.48} \\
        \methodcite{ResidualKD}{ResidualKD} & \result{46.75}{1.86} & \result{39.43}{1.86} & \result{68.25}{1.06} & \result{55.64}{1.25} & \result{52.52}{1.11} \\
        \methodcite{Causal Distillation}{Causal_Distillation_baseline} & \result{56.51}{1.27} & \bestresult{49.19}{1.27} & \result{74.07}{0.00} & \result{62.34}{0.55} & \result{60.53}{0.75} \\
        \methodcite{Circuit Distillation}{Circuit_Distillation} & \result{38.01}{1.41} & \result{33.33}{0.93} & \result{61.38}{2.68} & \result{50.79}{2.52} & \result{45.88}{1.78} \\
        \methodcite{CSM}{CSM} & \result{52.85}{3.07} & \result{45.53}{3.92} & \result{74.69}{0.81} & \bestresult{63.32}{0.85} & \result{59.10}{1.93} \\
        \methodcite{AMiD}{AMiD} & \result{53.25}{2.31} & \result{45.32}{1.27} & \result{73.63}{0.76} & \result{62.61}{0.31} & \result{58.71}{0.90} \\
        \methodcite{ULD}{ULD_baseline} & \result{51.83}{2.66} & \result{44.51}{2.80} & \result{73.46}{1.25} & \result{61.82}{1.88} & \result{57.90}{1.97} \\
        \midrule
        Naive KD + RCD & \bestresult{56.71}{0.86} & \result{48.14}{2.59} & \bestresult{75.40}{0.56} & \result{63.10}{0.19} & \bestresult{60.84}{0.96} \\
        ABKD + RCD & \result{54.57}{1.29} & \result{47.26}{0.43} & \result{73.02}{0.37} & \result{62.43}{0.05} & \result{59.32}{0.52} \\
        \midrule
        \multirow{2.5}{*}{\textbf{Method}} & \multicolumn{5}{c}{\textbf{DeepSeek-Coder-6.7B-Instruct $\rightarrow$ DeepSeek-Coder-1.3B}} \\
        \cmidrule(lr){2-6}
        & \textbf{HumanEval} & \textbf{HumanEval+} & \textbf{MBPP} & \textbf{MBPP+} & \textbf{Avg.} \\
        \midrule
        $\mathcal{F}_{\mathrm T}$ & 71.34 & 62.20 & 77.78 & 67.46 & 69.69 \\
        $\mathcal{F}_{\mathrm S}$ & 32.93 & 26.83 & 57.41 & 48.15 & 41.33 \\
        SFT & 39.63 & 35.98 & 63.76 & 50.79 & 47.54 \\
        \midrule
        \methodcite{Naive KD}{knowledge_distillation_hinton} & \result{35.57}{0.35} & \result{31.10}{0.00} & \result{61.02}{0.15} & \result{50.00}{0.70} & \result{44.42}{0.14} \\
        \methodcite{SeqKD}{kim-rush-2016-sequence} & \result{33.74}{1.27} & \result{28.46}{2.14} & \result{60.67}{0.40} & \result{49.65}{0.85} & \result{43.13}{0.91} \\
        \methodcite{ABKD}{ABKD} & \result{37.40}{1.27} & \result{32.32}{0.61} & \result{62.17}{1.06} & \result{50.97}{1.55} & \result{45.71}{1.05} \\
        \methodcite{ResidualKD}{ResidualKD} & \result{36.39}{1.41} & \bestresult{32.93}{1.22} & \result{61.46}{1.33} & \result{49.73}{1.15} & \result{45.13}{0.82} \\
        \methodcite{Causal Distillation}{Causal_Distillation_baseline} & \result{35.78}{1.27} & \result{31.51}{1.27} & \result{61.38}{0.80} & \result{50.62}{0.80} & \result{44.82}{0.84} \\
        \methodcite{Circuit Distillation}{Circuit_Distillation} & \result{27.13}{1.06} & \result{23.63}{1.04} & \result{15.81}{2.92} & \result{13.62}{2.35} & \result{20.05}{1.20} \\
        \methodcite{CSM}{CSM} & \result{35.98}{0.61} & \result{30.90}{0.35} & \result{61.20}{1.22} & \result{50.26}{1.59} & \result{44.58}{0.61} \\
        \methodcite{AMiD}{AMiD} & \result{36.39}{0.35} & \result{31.10}{0.61} & \result{63.23}{1.47} & \result{51.68}{1.98} & \result{45.59}{1.03} \\
        \methodcite{ULD}{ULD_baseline} & \result{36.39}{0.35} & \result{32.32}{0.61} & \result{62.88}{0.31} & \result{51.41}{0.31} & \result{45.75}{0.11} \\
        \midrule
        Naive KD + RCD & \result{35.98}{0.93} & \result{30.49}{0.70} & \result{61.90}{0.79} & \result{49.74}{0.40} & \result{44.53}{0.37} \\
        ABKD + RCD & \bestresult{39.63}{0.67} & \bestresult{32.93}{0.46} & \bestresult{63.76}{0.65} & \bestresult{52.12}{0.55} & \bestresult{47.11}{0.57} \\
        \bottomrule
    \end{tabular*}
    \caption{Comparison of pass@1 accuracy (\%) for code generation task. Results are reported as mean $\pm$ std over three independent trials, and the best KD result in each column is shown in \textbf{bold}.}
    \label{tab:code_main_results}
\end{table*}

\textbf{Baseline methods.}
We compare RCD with representative KD methods. 
Specifically, for output-level alignment, we consider Supervised Fine-Tuning (SFT), Naive KD~\citep{knowledge_distillation_hinton}, and Sequence-Level Knowledge Distillation (SeqKD)~\citep{kim-rush-2016-sequence}, which respectively learn from ground-truth responses, next-token distributions given by teacher model, and response sequences generated by teacher model. We also consider several recently proposed output-level alignment methods, 
including $\alpha$-$\beta$ Divergence (ABKD)~\citep{ABKD}, Concrete Score Matching (CSM)~\citep{CSM}, $\alpha$-Mixture Assistant Distribution (AMiD)~\citep{AMiD}, and Universal Logit Distillation (ULD)~\citep{ULD_baseline}. 
For intermediate representation-level alignment, we consider ResidualKD~\citep{ResidualKD}, which corrects student's residual representations; Causal Distillation~\citep{Causal_Distillation_baseline}, which aligns outputs under representational interventions; and Circuit Distillation~\citep{Circuit_Distillation}, which aligns component-wise representations. 
Together, these baseline methods enable a comprehensive evaluation of RCD for reasoning transfer.

The results in Tab.~\ref{tab:math_main_results} and Tab.~\ref{tab:code_main_results} show that the best RCD variants outperform the state-of-the-art KD methods in average accuracy across all the model pairs. Specifically, for mathematical reasoning task, Naive KD + RCD improves the average accuracy of Naive KD by 6.00\% and 7.80\% on Qwen2-Math and Qwen2.5-Math, respectively. Additionally, ABKD + RCD exceeds Causal Distillation by 10.22\% and 2.81\% and Circuit Distillation by 22.56\% and 17.72\% in average accuracy. These results suggest that aligning the predictive effects of model-inherent circuits can be more effective than component-wise alignment of intermediate representations. Moreover, for code generation with DeepSeek-Coder model series, ABKD + RCD improves average accuracy by 3.06\% when compared with ABKD, suggesting that our RCD can improve reasoning transfer beyond output-level alignment.
Overall, these results show that leveraging model-inherent computations improves reasoning transfer from teacher model to student model.

\begin{figure*}[!t]
    \centering
    \begin{minipage}[t]{0.323\textwidth}
        \centering
        \includegraphics[width=\linewidth]{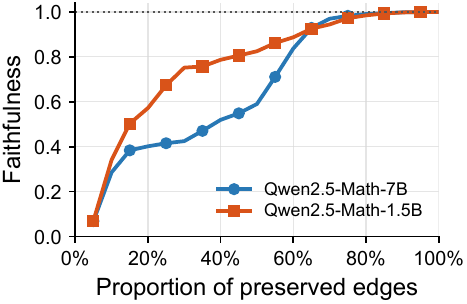}\\[-2pt]
        \small (a) Faithfulness
    \end{minipage}\hfill
    \begin{minipage}[t]{0.323\textwidth}
        \centering
        \includegraphics[width=\linewidth]{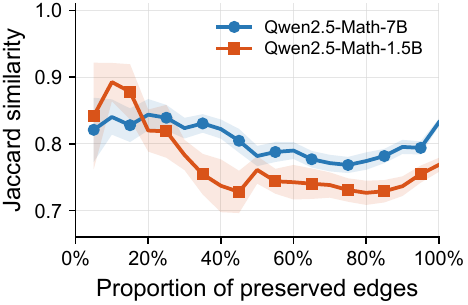}\\[-2pt]
        \small (b) Stability
    \end{minipage}\hfill
    \begin{minipage}[t]{0.323\textwidth}
        \centering
        \includegraphics[width=\linewidth]{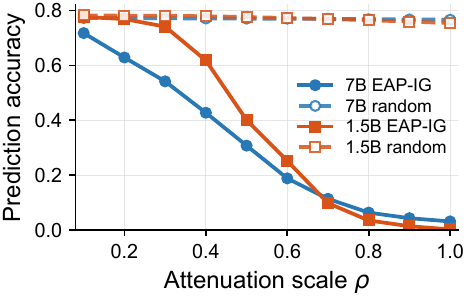}\\[-2pt]
        \small (c) Specificity
    \end{minipage}
    \caption{Analysis of discovered reasoning circuits for the Qwen2.5-Math model series. (a) Faithfulness is calculated via Eq.~\eqref{eq:circuit_faithfulness}; (b) stability is measured by pairwise Jaccard similarity across ten independent runs; and (c) specificity is assessed by comparing the accuracy after attenuating either the discovered circuit or randomly selected edges.}
    \label{fig:circuit_ablation_analysis}
\end{figure*}

\subsection{Additional Algorithmic Studies}

\paragraph{Analysis of discovered circuits.} We analyze the faithfulness, stability, and specificity of the discovered circuits for the Qwen2.5-Math series, and the empirical results are illustrated in Fig.~\ref{fig:circuit_ablation_analysis}. Specifically, faithfulness is calculated via Eq.~\eqref{eq:circuit_faithfulness}, which characterizes the task performance of the circuit constructed by preserving a certain proportion of edges with the largest absolute attribution scores $|\widehat{s}_{M,e}|$. Moreover, stability is evaluated via the Jaccard similarity (namely, $|C_1\cap C_2|/|C_1\cup C_2|$ for two circuits $C_1$ and $C_2$) across ten independent runs of the circuit discovery process, and specificity is evaluated by comparing the task performance of the discovered circuit with that of a size-matched circuit containing randomly selected Transformer edges. Fig.~\ref{fig:circuit_ablation_analysis}(a) shows that preserving the top 25\% of edges ranked by $|\widehat{s}_{M,e}|$ retains 70\% of the task capability of Qwen2.5-Math-1.5B. This finding is consistent with prior multi-task evaluations, which have demonstrated that EAP-IG is capable of identifying faithful circuits underlying diverse model capabilities~\citep{EAP_IG_faithfulness,mueller2025mib}. Additionally, Fig.~\ref{fig:circuit_ablation_analysis}(b) shows that the circuit estimates exhibit little variation across independent runs, providing evidence of statistical reliability that faithfulness alone cannot establish~\citep{Stability_circuits}. 
Finally, Fig.~\ref{fig:circuit_ablation_analysis}(c) shows that attenuating the discovered circuit reduces accuracy more than attenuating a size-matched random circuit. This supports the usage of attenuation in Sec.~\ref{sec:effect_alignment} to assess the contribution of a reasoning circuit to task-relevant predictions.

\paragraph{Ablation studies on circuits, reasoning transitions, and token selection strategies.}
To evaluate the contribution of each component, we conduct ablation studies on Qwen2.5-Math. We follow the settings in Tab.~\ref{tab:math_main_results} and use Naive KD as the base loss function, varying only the component under study.
In Tab.~\ref{tab:rcd_ablation}, (a) replaces the discovered circuit with a random circuit, and the corresponding result indicates the specificity of the discovered circuit in distillation. It also suggests that performance improvement cannot simply be attributed to perturbation consistency for both models.  
Moreover, (b) shows that distilling at randomly selected tokens yields lower accuracy than distilling at high-entropy token positions. This suggests that distilling predictive effects at high-entropy tokens~\citep{beyond_the_80_20_rule} is critical for capability transfer. 
Additionally, full RCD (f) outperforms all three single-mode variants (c)–(e), suggesting that different reasoning transitions reveal complementary sets of critical edges.

\begin{table}[!t]
    \centering
    \footnotesize
    \setlength{\tabcolsep}{3pt}
    \begin{tabular*}{\columnwidth}{@{\extracolsep{\fill}}clc@{}}
        \toprule
        & \textbf{Variant} & \textbf{Accuracy (\%)} \\
        \midrule
        (a) & Random circuit & 72.46 \\
        (b) & Random token selection strategy & 73.73 \\
        (c) & w/ prompt-to-reasoning mode & 68.35 \\
        (d) & w/ step-to-next-step mode & 69.72 \\
        (e) & w/ reasoning-to-answer mode & 70.51 \\
        \midrule
        (f) & RCD & \textbf{75.26} \\
        \bottomrule
    \end{tabular*}
    \caption{Ablation results on the Qwen2.5-Math series, averaged over GSM8K and MATH. Each w/ variant uses only the top 500 edges of a specific mode.}
    \label{tab:rcd_ablation}
\end{table}

\paragraph{Additional Empirical Analyses.} Due to space limitations, additional experiments on the justification of theoretical results, parametric sensitivity analysis, the effectiveness of RCD in alleviating capacity gap, and the comparison between RCD and \mbox{DistiLLM-2}~\citep{DistiLLM_v2} (a representative method that uses both training data and student-generated data) are
deferred to Appendix~\ref{sec:ablation_in_appendix}. The corresponding experimental results show that RCD achieves better overall performance than \mbox{DistiLLM-2}, and RCD is effective in handling the capacity gap between teacher and student. Additionally, we provide an analysis of the performance--runtime trade-off for all methods, which shows that RCD achieves the best performance while incurring moderate computational overhead.

\section{Conclusion}
In this paper, we study knowledge distillation for LLMs to transfer high-level reasoning capability from teacher model to student model. We use reasoning circuits to characterize the internal computations reflecting such reasoning capability. To leverage the overall predictive effects of circuits for reasoning transfer, we propose model-inherent Reasoning Circuit Distillation (RCD). RCD identifies the reasoning circuits of teacher and student via EAP-IG and aligns their predictive effects by matching the logit variations induced by circuit attenuation. We theoretically prove that, under mild conditions, the effect discrepancy defined over ground-truth reasoning circuits vanishes as the proposed RCD loss shrinks. Experiments on mathematical reasoning and code generation show that RCD can improve reasoning transfer beyond output-level alignment.

\section*{Limitations}
\noindent
    The current formulation of RCD computes the discrepancy between logit variations over a shared vocabulary. Extending RCD to teacher and student models with different tokenizers and vocabularies requires further investigation.
    Moreover, a circuit discovery technique that can adjust the reasoning circuit for a dynamically trained model is not developed in our paper. Since it is expensive to discover a circuit for a given model checkpoint, the reasoning circuit adopted for each student model is kept fixed during training.

\bibliography{reference}

\newpage
\appendix

\section{Comparisons of Circuits for Distinct Models}
\label{sec:comparisons_of_circuits_for_distinct_models}

In this section, we provide additional analyses and empirical results to support the claim that models with different architectures and parameter scales have distinct reasoning circuits. We first conduct qualitative and quantitative comparisons between models of different scales within the same family to examine differences in their reasoning circuits. We then extend the analysis to multiple model families, comparing circuit similarity and performing cross-task retrieval to examine whether circuits retain model-inherent structure across tasks. Together, these experiments provide empirical support for our claim that reasoning circuits differ across models.

\begin{figure*}[!t]
    \centering
    \includegraphics[width=1.0\textwidth]{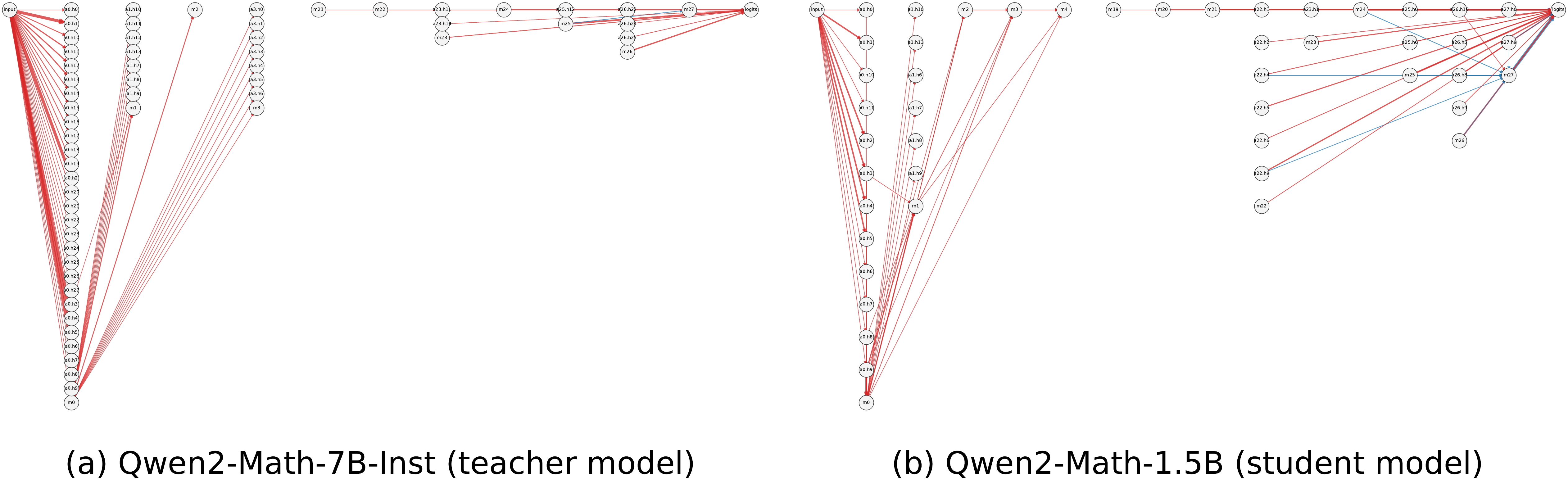}
    \caption{The reasoning circuits of Qwen2-Math-7B-Instruct and Qwen2-Math-1.5B, each containing the 80 edges with the largest absolute values of attribution scores obtained by EAP-IG. Blue and red edges denote positive and negative attribution scores, respectively, while edge thickness represents attribution magnitude. In this figure, the 7B model concentrates more critical edges along direct paths from the input to early attention heads, whereas the 1.5B model distributes its critical edges across early attention and MLP paths as well as late attention-to-output connections.}
    \label{fig:qwen2_math_reasoning_circuits}
\end{figure*}

\begin{figure*}[!t]
    \centering
    \includegraphics[width=1.0\textwidth]{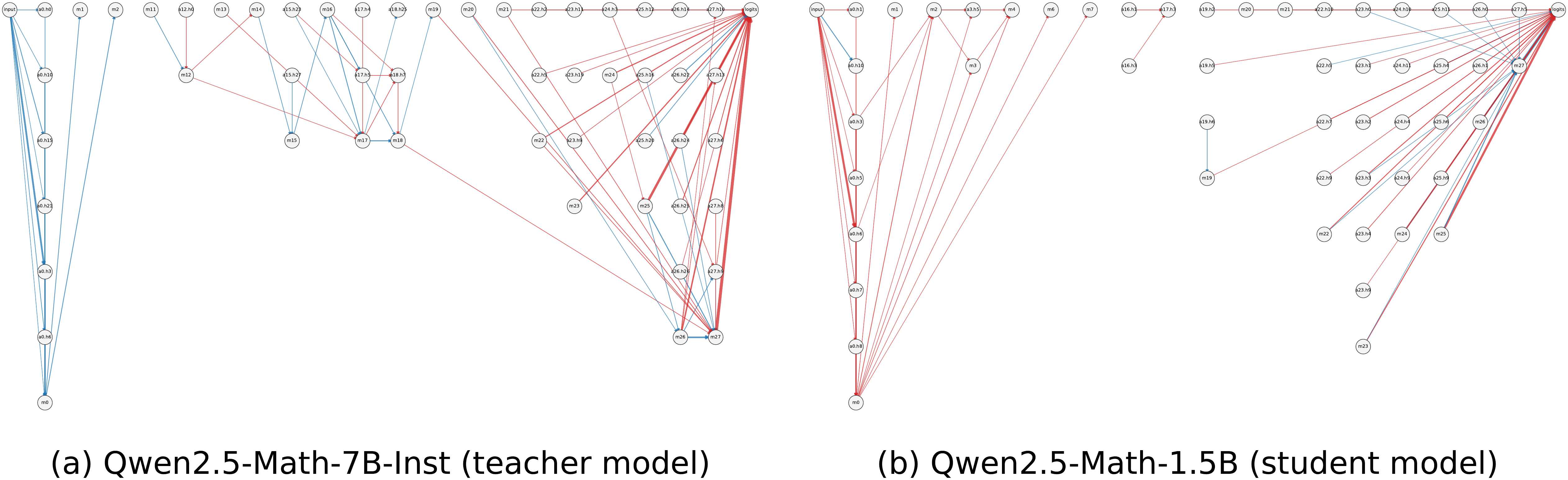}
    \caption{The reasoning circuits of Qwen2.5-Math-7B-Instruct and Qwen2.5-Math-1.5B. Blue and red edges denote positive and negative attribution scores, respectively, while edge thickness represents attribution magnitude. Although both models contain 28 Transformer layers, their critical edges differ substantially: the 7B model relies more on MLP chains in the intermediate and later layers, whereas the 1.5B model routes more edges from late attention heads directly to the output.}
    \label{fig:qwen25_math_reasoning_circuits}
\end{figure*}

\begin{figure*}[!t]
    \centering
    \includegraphics[width=1.0\textwidth]{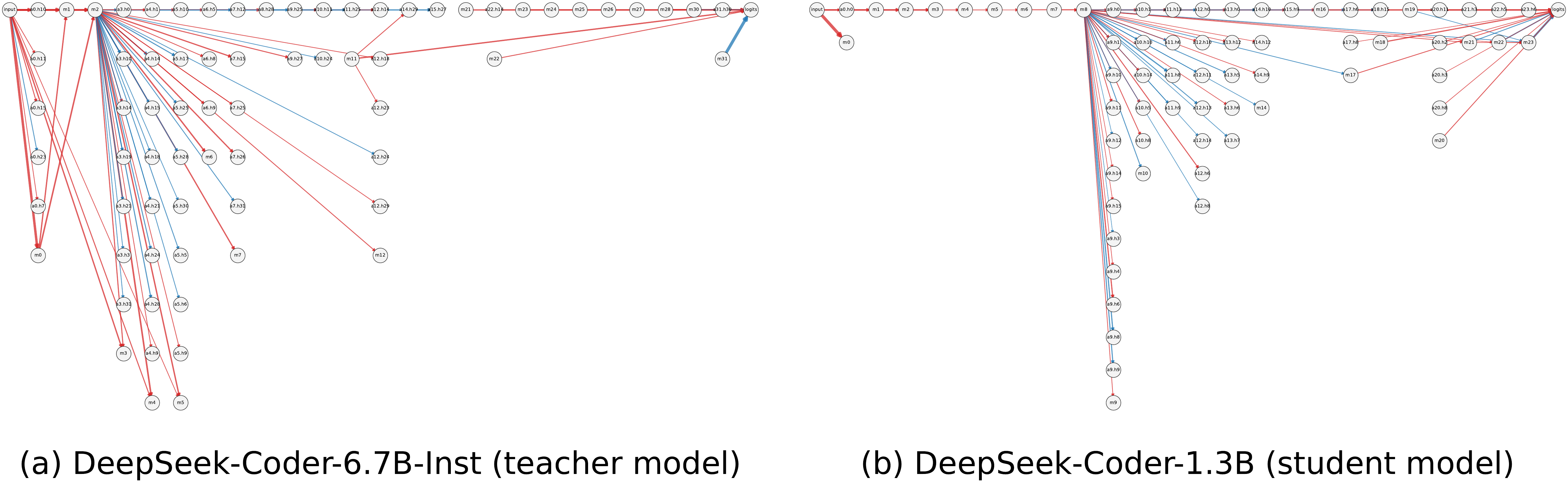}
    \caption{The reasoning circuits of DeepSeek-Coder-6.7B-Instruct and DeepSeek-Coder-1.3B. Blue and red edges denote positive and negative attribution scores, respectively, while edge thickness represents attribution magnitude. In this figure, prominent MLP-to-attention connections originate near an early MLP block in the 6.7B circuit and a later block in the 1.3B circuit. The shared branching pattern and different downstream connections illustrate both common structure and model-dependent variation in the discovered circuits.}
    \label{fig:deepseek_coder_reasoning_circuits}
\end{figure*}

\paragraph{Qualitative analysis.} We first provide qualitative analysis on the circuits discovered by EAP-IG. Specifically, following the visualization protocol of Fig.~\ref{fig: example_reasoning_circuits}, we retain the 80 edges with the largest absolute attribution scores in each circuit. Within each model pair, we keep the task, procedure of circuit discovery, and the number of displayed edges fixed. \uline{These visualizations reveal model-dependent differences in the locations and connectivity of edges with high attribution scores.} As shown in Figs.~\ref{fig:qwen2_math_reasoning_circuits}--\ref{fig:deepseek_coder_reasoning_circuits}, the discovered teacher and student circuits contain different patterns of attention and MLP connections for both mathematical reasoning and code generation. The specific differences are summarized as follows:
\begin{itemize}[leftmargin=*,nosep]
    \item For the Qwen2-Math series (Fig.~\ref{fig:qwen2_math_reasoning_circuits}), the 7B model emphasizes the direct paths from the input to the attention heads in the early layers, while the 1.5B model also uses MLP modules in the early layers and the routes from the attention heads in the late layers to the output layer.
    \item For the Qwen2.5-Math series (Fig.~\ref{fig:qwen25_math_reasoning_circuits}), although both models have 28 layers, the 7B model relies on edges that connect the intermediate MLP modules to the late MLP modules, while the 1.5B model leverages more edges from the attention heads in the late layers to the output layer than its 7B counterpart.
    \item For the DeepSeek-Coder series (Fig.~\ref{fig:deepseek_coder_reasoning_circuits}), the 6.7B circuit contains prominent connections from an early MLP block to subsequent attention heads, whereas the 1.3B circuit exhibits a similar branching pattern at a later depth, with different downstream connections.
\end{itemize}
These distinctions persist between the equally deep Qwen2.5-Math models in Fig.~\ref{fig:qwen25_math_reasoning_circuits}, \uline{which indicates that these differences cannot be attributed solely to network depth.} Together with Fig.~\ref{fig: example_reasoning_circuits}, these results support our claim that reasoning circuits are model-inherent. This finding also motivates us to align the overall predictive effects of the discovered circuits, since matching the representations of individual components, as in Circuit Distillation~\citep{Circuit_Distillation}, may overlook their joint contribution to next-token prediction.

\paragraph{Quantitative analysis.} We also conduct quantitative analysis to examine structural overlap across model scales relative to the variability of circuit discovery within each model. We quantify overlap via the Jaccard score $J(A,B)=|A\cap B|/|A\cup B|$, where $A$ and $B$ are the edge sets of the two circuits. For each model pair on a given task, we use the same 200 examples and five integration steps. For each model, we select the 80 edges with the largest absolute attribution scores in each mode and take their union as its task-relevant circuit. The exact-edge comparison retains all layer, module, attention-head, and Q/K/V coordinates, whereas the head-invariant comparison removes head indices and merges duplicate connections with the same source, destination, and Q/K/V type. The mappings used in both comparisons are defined in the paragraph “Mathematical definitions of circuit comparisons” below. 

Tab.~\ref{tab:cross_scale_circuit_overlap} reports average Jaccard scores of 0.198 and 0.378 for the exact-edge comparison and the head-invariant comparison, respectively. The increase in overlap after removing head indices indicates shared layer-level structure, while the overlap remains substantially lower than one. These empirical results suggest that teacher and student still differ considerably in their reasoning circuits.

Furthermore, we examine whether the observed circuit differences can be explained by sampling randomness alone. Specifically, we repeat circuit discovery on ten bootstrap samples of 200 examples for each Qwen2.5-Math model, and we select the top-300 edges by absolute attribution score in each mode to obtain the reasoning circuit. Empirically, across the $\binom{10}{2}=45$ replicate pairs, the within-model exact-edge Jaccard scores have a mean and standard deviation of $0.834\pm0.028$ for 7B and $0.740\pm0.039$ for 1.5B. For comparison, the circuits discovered from the original samples with the same discovery procedure yield cross-model exact-edge and head-invariant scores of 0.180 and 0.394, respectively. Therefore, within-model exact-edge overlap is substantially higher than cross-model exact-edge overlap. \uline{This suggests that sampling variability alone is unlikely to account for the observed differences between the discovered teacher and student circuits.}

\begin{table*}[!t]
    \centering
    \begin{minipage}[t]{0.49\textwidth}
        \centering

        \small
        \setlength{\tabcolsep}{4.2pt}
        \begin{tabular}{lcc}
            \toprule
            \textbf{Model Pair} & \textbf{Exact} & \textbf{Head-Invariant} \\
            \midrule
            Qwen2.5-Math & 0.163 & 0.333 \\
            Qwen2-Math & 0.251 & 0.422 \\
            Qwen2.5-Coder & 0.209 & 0.444 \\
            Qwen2-IF & 0.168 & 0.311 \\
            \midrule
            Average & 0.198 & 0.378 \\
            \bottomrule
        \end{tabular}
        \caption{Cross-scale Jaccard overlap on the same task.}
        \label{tab:cross_scale_circuit_overlap}
    \end{minipage}\hfill
    \begin{minipage}[t]{0.49\textwidth}
        \centering

        \small
        \setlength{\tabcolsep}{4.2pt}
        \begin{tabular}{lcc}
            \toprule
            \textbf{Comparison} & \textbf{Exact} & \textbf{Normalized} \\
            \midrule
            Same model & 0.342 & 0.357 \\
            Different models & 0.071 & 0.082 \\
            \bottomrule
        \end{tabular}
        \caption{Circuit overlap within and across models.}
        \label{tab:cross_task_circuit_overlap}
    \end{minipage}
\end{table*}

\paragraph{Cross-architecture analysis.} We extend the comparison to eleven models from four families, spanning parameter scales from 70M to 12B, namely, Gemma-3-1B-pt, Gemma-3-4B-pt, and Gemma-3-12B-pt; Qwen3-0.6B-Base, Qwen3-1.7B, Qwen3-4B, and Qwen3-8B; Pythia-70M-deduped, Pythia-410M-deduped, and Pythia-1B-deduped; and Phi-2 (2.7B). The tasks considered are mathematical reasoning, code generation, and instruction following. Our framework distinguishes three modes introduced in Sec.~\ref{sec:circuit_discovery}, namely, prompt-to-reasoning, step-to-next-step, and reasoning-to-answer. For each model and task, we use 200 examples per mode and five integration steps for circuit discovery via the EAP-IG method. Moreover, we take the union of the per-mode top-80 edges ranked by absolute attribution scores in Eq.~\eqref{eq:eap_ig_score} as the discovered reasoning circuit for each model on each task. 

In Tab.~\ref{tab:cross_task_circuit_overlap}, ``Same model'' reports the mean overlap over 33 comparisons between different tasks within the same model. ``Different models'' reports the mean overlap over 495 comparisons between distinct models, including 165 same-task comparisons and 330 cross-task comparisons. The normalized comparison matches attention heads by representation similarity and groups MLP blocks by relative depth, as described in the paragraph ``Representation-based normalization'' below. \uline{On average, overlap between circuits from different tasks of the same model is higher than overlap between circuits from different models, under both exact-edge and normalized comparisons.}

\begin{figure*}[!t]
    \centering
    \begin{minipage}[t]{0.495\textwidth}
        \centering
        \includegraphics[width=\linewidth,height=0.39946\linewidth]{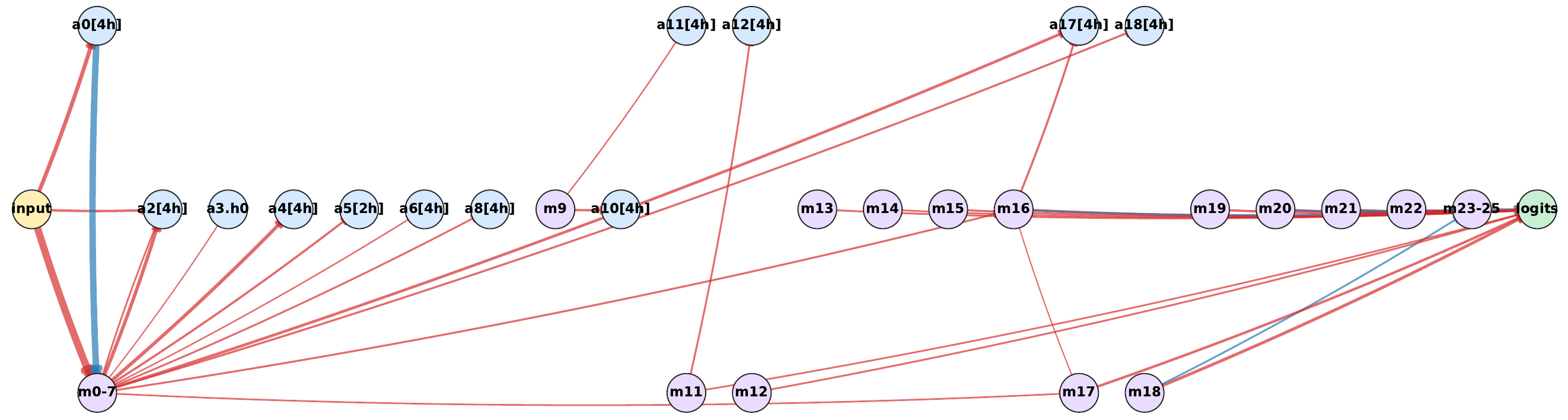}\\[-2pt]
        \small (a) Gemma-3-1B-pt
    \end{minipage}\hfill
    \begin{minipage}[t]{0.495\textwidth}
        \centering
        \includegraphics[width=\linewidth]{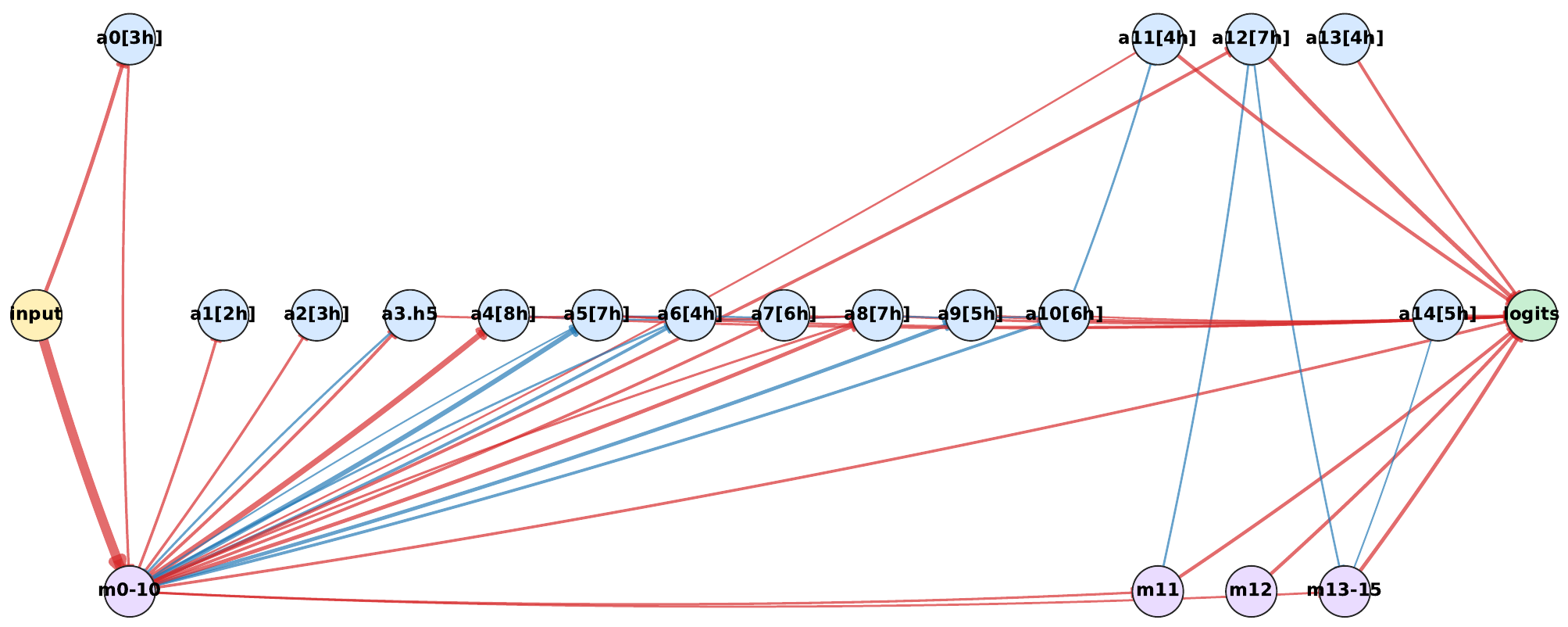}\\[-2pt]
        \small (b) Pythia-1B-deduped
    \end{minipage}
    \caption{Task-relevant reasoning circuits (for mathematical reasoning task) from two model architectures at a similar parameter scale. Each compact circuit aggregates the union of the per-mode top-80 edges. In both figures, blue lines and red lines denote positive attribution scores and negative attribution scores, respectively, and line width represents the aggregated attribution magnitude. Moreover, the blue circles represent the attention modules while the purple circles denote the MLP modules. The reasoning circuit of Gemma-3-1B-pt contains more MLP blocks than that of Pythia-1B-deduped.}
    \label{fig:cross_architecture_reasoning_circuits}
\end{figure*}

\uline{Circuits discovered on different tasks retain sufficient model-inherent structure to identify the model that produced them.} To examine this, we perform cross-task retrieval: a circuit from one task is compared with the circuits of all eleven models on another task, and the model with the highest Jaccard similarity is selected. A retrieval is counted as correct only if the actual model ranks strictly above all other candidates; ties count as failures. Exact-edge and normalized retrieval achieve accuracies of 92.4\% (61/66) and 97.0\% (64/66), respectively, compared with the random baseline of 9.1\% (1/11). Fig.~\ref{fig:cross_architecture_reasoning_circuits} provides a complementary visualization of different attention and MLP connections in similarly sized Gemma-3-1B and Pythia-1B models on mathematical reasoning.

\uline{In summary, these results support the conclusion that different models have distinct reasoning circuits.} This motivates us to propose model-inherent Reasoning Circuit Distillation (RCD), which aligns the predictive effects of reasoning circuits for effective reasoning transfer.

\paragraph{Mathematical definitions of circuit comparisons.}
Let $a_{\ell,h}$ denote the $h$-th attention head in layer $\ell$ and let $m_\ell$ denote the MLP in that layer, with layers indexed from zero. The node maps for exact and head-invariant comparisons are
\begin{equation}
    \begin{aligned}
        &\phi^{\mathrm{ex}}(a_{\ell,h})=(\mathrm{attn},\ell,h),\quad \phi^{\mathrm{hi}}(a_{\ell,h})=(\mathrm{attn},\ell), \\
        &\phi^{\mathrm{ex}}(m_\ell)=(\mathrm{mlp},\ell),\quad \phi^{\mathrm{hi}}(m_\ell)=(\mathrm{mlp},\ell).
    \end{aligned}
\end{equation}
Both maps preserve the distinct input and output nodes. For an edge $e=(u_e,v_e)$, let $q_e\in\{\mathrm Q,\mathrm K,\mathrm V,\varnothing\}$ identify the type of destination node $v_e$, with $\varnothing$ used for edges into MLP blocks or the output node. Given a node map $\phi$, we denote the Jaccard similarity between two circuits $C_A$ and $C_B$ as $J_\phi(C_A,C_B)$, which is given by
\begin{equation}
    J_\phi(C_A,C_B)=\frac{|\Phi_\phi(C_A)\cap\Phi_\phi(C_B)|}
        {|\Phi_\phi(C_A)\cup\Phi_\phi(C_B)|},
\end{equation}
where $\Phi_\phi(C)=\{(\phi(u_e),\phi(v_e),q_e):e\in C\}$. By this definition, exact overlap (with the mapping $\phi^{\mathrm{ex}}$) measures agreement in architectural coordinates, while head-invariant overlap (with the mapping $\phi^{\mathrm{hi}}$) measures agreement in layer-level topology without establishing functional head correspondence.

\paragraph{Representation-based normalization.}
For each model pair $(A,B)$, we determine head correspondence from a fixed set of $n_{\mathrm{cal}}=200$ mathematical reasoning examples shared by all models. Once the attention heads of two models are matched, we use this fixed matching to compare their circuits across all tasks. For $M\in\{A,B\}$ and a head $u=a_{\ell,h}$, let $R_{M,u}\in\mathbb{R}^{n_{\mathrm{cal}}\times d^{\mathrm{head}}_M}$ contain its output representations before the attention output projection, where $d^{\mathrm{head}}_M$ is the head dimension. Each row averages the head output over the text-token positions of one calibration example, excluding padding and the initial special token. Rows with the same index correspond to the same calibration example across models. We use linear centered kernel alignment (CKA) to compare heads with potentially different feature dimensions, and the similarity $S(u,v)$ is given by
\begin{equation}
    S(u,v)=\frac{\langle G_{A,u},G_{B,v}\rangle_{\mathrm{F}}} {\|G_{A,u}\|_{\mathrm{F}}\|G_{B,v}\|_{\mathrm{F}}},
\end{equation}
where $G_{M,u}=H R_{M,u}R_{M,u}^{\top}H$ and $H=I-\frac{\boldsymbol{1}\boldsymbol{1}^{\top}}{n_{\mathrm{cal}}}$.
Here, $I$ is the $n_{\mathrm{cal}}\times n_{\mathrm{cal}}$ identity matrix, $\boldsymbol{1}$ is the vector of ones, and $\langle\cdot,\cdot\rangle_{\mathrm{F}}$ is the Frobenius inner product.

Let $U_0$ and $V_0$ contain all attention heads of models $A$ and $B$, respectively. Next, we greedily select the most similar remaining pair $(u_k, v_k)$ via $(u_k,v_k)\in\operatorname*{arg\,max}_{u\in U_{k-1},\,v\in V_{k-1}} S(u,v)$ and remove both heads to obtain $U_k=U_{k-1}\setminus\{u_k\}$ and $V_k=V_{k-1}\setminus\{v_k\}$.
This procedure continues for $k$ from one to $\min\{|U_0|,|V_0|\}$. Finally, we can obtain a one-to-one matching for the elements in the two head sets of model $A$ and model $B$.

For the model pair $(A,B)$, we assign a common label $(\mathrm{attn},k)$ to both heads in the \mbox{$k$-th} matched pair. An unmatched head keeps a model-specific label, so edges involving it are not counted as shared edges between the two models. Additionally, MLP modules are mapped by relative depth, with $b_M(\ell)=\lfloor8\ell/L_M\rfloor$ for a model with $L_M$ layers. Finally, the mapping function is defined as
\begin{equation}
    \begin{aligned}
                &\phi_M^{A,B}(w)=\\
        &\left\{\begin{array}{@{}l@{}}
            (\mathrm{attn},k), \quad w=u_k\text{ in }A\text{ or }w=v_k\text{ in }B,\\
            (\mathrm{unmatched},M,\ell,h),\,w=a_{\ell,h}\text{ is unmatched},\\
            (\mathrm{mlp},b_M(\ell)), \quad w=m_\ell,\\
            w, \quad w\in\{\mathrm{input},\mathrm{output}\}.
        \end{array}\right.
    \end{aligned}
\end{equation}
Based on this definition, the Jaccard overlap for two given models is $J(\Phi_{\phi_A^{A,B}}(C_A),\Phi_{\phi_B^{A,B}}(C_B))$. When we compare two tasks of the same model, each attention head is matched to itself, while MLP blocks are still grouped by relative depth. These maps are defined separately for each model pair and are fixed independently of the circuit edges being compared. 

\section{Algorithm Description for Reasoning Circuit Distillation}
\label{sec:algorithm_description}

Algorithm~\ref{alg:rcd} summarizes the complete procedure of Reasoning Circuit Distillation (RCD) introduced in Sec.~\ref{sec:effect_alignment}.

\begingroup
\makeatletter
\let\rcd@ruledstyle\fs@ruled
\def\fs@ruled{%
    \rcd@ruledstyle
    \let\rcd@toprule\@fs@pre
    \let\rcd@midrule\@fs@mid
    \let\rcd@bottomrule\@fs@post
    \def\@fs@pre{{\color{black}\rcd@toprule}}%
    \def\@fs@mid{{\color{black}\rcd@midrule}}%
    \def\@fs@post{{\color{black}\rcd@bottomrule}}%
}
\makeatother
\begin{algorithm*}[!t]
    \caption{Reasoning Circuit Distillation (RCD)}
    \label{alg:rcd}
    \begin{algorithmic}[1]
        \STATE \textbf{Input:} The teacher model $\mathcal{F}_{\mathrm T}$ and the pre-trained student model $\mathcal{F}_{\mathrm S}$; the training dataset $\mathcal{D}=\{(x^i,y^i)\}_{i=1}^{N}$, with $X^i=(x^i,y^i)$; the dataset $\mathcal{P}$ for circuit discovery; the set of modes $\mathcal{R}$; and the base loss $\mathcal{L}_{\mathrm{base}}$.
        \STATE \textbf{Hyperparameters:} Number of discovery pairs $n$; number of interpolation points $m$; number of selected edges $K_{\mathrm{eg}}$ for each mode; batch-level token budget $K_H$; attenuation scale $\rho$; coefficient $\lambda_{\mathrm{RCD}}$ for the RCD loss function; and the number of training epochs $E_{\mathrm{tr}}$.
        \FOR{$M\in\{\mathrm T,\mathrm S\}$}
            \FOR{each mode $r\in\mathcal{R}$}
                \STATE Construct $n$ pairs of $(X,X^{cf})$ from $\mathcal{P}$ according to the source and target spans of mode $r$;
                \STATE Compute the estimated attribution score $\widehat{s}_{M,e}^r$ for every $e\in\mathcal{E}_M$ via Eq.~\eqref{eq:eap_ig_score};
                \STATE Obtain the circuit $\widehat{C}_M^r\leftarrow\operatorname*{arg\,max}_{C\subseteq\mathcal{E}_M,\,|C|=K_{\mathrm{eg}}}\sum_{e\in C}|\widehat{s}_{M,e}^r|$;
            \ENDFOR
            \STATE Derive the union circuit $\widehat{C}_M\leftarrow\bigcup_{r\in\mathcal{R}}\widehat{C}_M^r$;
        \ENDFOR
        \STATE Freeze the teacher parameters and keep the edge sets $\widehat{C}_{\mathrm T}$ and $\widehat{C}_{\mathrm S}$ fixed during distillation;
        \FOR{$q=1,\ldots,E_{\mathrm{tr}}$}
            \FOR{each mini-batch $\mathcal{B}\subset\mathcal{D}$}
                \STATE Compute logits $\boldsymbol{z}_{M,t}(\varnothing;X^i,\rho)$, $\forall\,X^i\in\mathcal{B}$, $M\in\{\mathrm T,\mathrm S\}$;
                \STATE Compute predictive entropy $H_t^i\leftarrow-\sum_{v\in\mathcal V}p_t^i(v)\log p_t^i(v)$, where $p_t^i(v)$ is the predictive probability of $\mathcal{F}_{\mathrm T}$;
                \STATE Choose token allocation $k_i\propto|\mathcal{T}(X^i)|$, with $\sum_{X^i\in\mathcal{B}}k_i=\min\{K_H,\sum_{X^i\in\mathcal{B}}|\mathcal{T}(X^i)|\}$;
                \STATE Selected positions $\mathcal{H}^i\leftarrow\operatorname*{arg\,max}_{\mathcal{H}\subseteq\mathcal{T}(X^i),\,|\mathcal{H}|=k_i}\sum_{t\in\mathcal{H}}H_t^i$, $\forall\,X^i\in\mathcal{B}$;
                \STATE Apply intervention $\operatorname{do}\!\left(e\leftarrow(1-\rho)\mathbf{Z}^{\mathrm{out}}_{M,u_e}(X^i)\right)$ for each $e\in\widehat{C}_M$, and compute the logits $\boldsymbol{z}_{M,t}(\widehat{C}_M;X^i,\rho)$, $\forall\,M\in\{\mathrm T,\mathrm S\}$;
                \STATE Compute circuit effects $\boldsymbol{\Delta}_{M,t}(\widehat{C}_M;X^i,\rho)$ via Eq.~\eqref{eq:discovered_circuit_effect}, $\forall\,t\in\mathcal{H}^i$, $M\in\{\mathrm T,\mathrm S\}$;
                \STATE Compute RCD loss $\mathcal{L}_{\mathrm{RCD}}$ over $\mathcal{B}$ via Eq.~\eqref{eq:rcd_loss};
                \STATE Total loss $\mathcal{L}\leftarrow\mathcal{L}_{\mathrm{base}}(\boldsymbol{\theta}_{\mathrm S})+\lambda_{\mathrm{RCD}}\mathcal{L}_{\mathrm{RCD}}$;
                \STATE Update $\boldsymbol{\theta}_{\mathrm S}$ by minimizing $\mathcal{L}$ with the AdamW Optimizer;
            \ENDFOR
        \ENDFOR
        \STATE \textbf{Output:} The distilled student model $\mathcal{F}_{\mathrm S}$.
    \end{algorithmic}
\end{algorithm*}
\endgroup

\paragraph{An example for mode-specific circuit discovery.}
For mathematical reasoning and code generation, our framework defines the same three modes introduced in Sec.~\ref{sec:circuit_discovery}: prompt-to-reasoning, step-to-next-step, and reasoning-to-answer. We illustrate them via a simple mathematical reasoning example. To this end, we first write the clean example as $X=(x,y)=(x,h_1,h_2,a)$, where $x$ is the prompt, $h_1$ and $h_2$ are consecutive reasoning steps, and $a$ is the final answer. Let $X^{\mathrm{cf}}=(x^{\mathrm{cf}},h_1^{\mathrm{cf}},h_2^{\mathrm{cf}},a^{\mathrm{cf}})$ be an independently sampled example from the discovery dataset $\mathcal{P}$ that supplies counterfactual activations. The following illustrative pair makes the source and target spans concrete.

\begin{table}[!htbp]
    \centering
\footnotesize\setlength{\tabcolsep}{2pt}
\begin{tabular}{@{}l>{\raggedright\arraybackslash}p{0.35\linewidth}>{\raggedright\arraybackslash}p{0.48\linewidth}@{}}
\toprule
Span & Clean example $X$ & Counterfactual example $X^{\mathrm{cf}}$ \\
\midrule
Prompt & Mia has 3 packs of stickers, with 4 stickers in each pack. She gives away 5 stickers. How many stickers does she have left? & Tom has 2 bags of marbles, with 8 marbles in each bag. He gives away 3 marbles. How many marbles does he have left? \\[3pt]
Step 1 & $h_1$: Mia starts with $3\times4=12$ stickers. & $h_1^{\mathrm{cf}}$: Tom starts with $2\times8=16$ marbles. \\[3pt]
Step 2 & $h_2$: After giving away 5, she has $12-5=7$ stickers. & $h_2^{\mathrm{cf}}$: After giving away 3, he has $16-3=13$ marbles. \\[3pt]
Answer & $a$: The answer is 7. & $a^{\mathrm{cf}}$: The answer is 13. \\
\bottomrule
\end{tabular}
\caption{An illustrative pair of clean and counterfactual examples for mathematical reasoning.}
\label{tab:illustrative_discovery_pair}
\end{table}

In the displays below, \textcolor{examplesource}{blue denotes the clean source span}, \textcolor{exampledonor}{ochre denotes its counterfactual counterpart}, and \textcolor{exampletarget}{green denotes the clean target span}. An arrow $s\leftarrow s^{\mathrm{cf}}$ means that the activations transmitted along the edge under evaluation at the positions of $s$ are replaced by activations from the aligned counterfactual span $s^{\mathrm{cf}}$. The text identifies the relevant positions; the intervention operates on hidden activations. Alignment is performed separately with each model's tokenizer. We choose a counterfactual span no longer than the clean source span and align their starting positions. If the counterfactual span is shorter, we append padding tokens to its end until the lengths match, assigning these padding positions an attention-mask value of zero. This preserves the positions of subsequent target tokens; counterfactual spans longer than the clean source span are excluded.

For mathematical reasoning, we separate the final answer from the reasoning trace and treat each nonempty line of the trace as a step. For code generation, we split the explanatory text into steps at blank lines, such as \verb|\n\n|. If this yields fewer than two steps, we try numbered or bulleted list boundaries, followed by sentence boundaries. Step-to-next-step discovery uses only examples with at least two steps and selects consecutive steps in their original order.

\medskip
\noindent\textbf{(1) Prompt-to-reasoning: prompt information supports the reasoning trace.}
\[
\underbrace{\textcolor{examplesource}{x}\ \leftarrow\ \textcolor{exampledonor}{x^{\mathrm{cf}}}}_{\text{source activation replacement}}
\qquad
\underbrace{\textcolor{exampletarget}{(h_1,h_2)}}_{\text{target tokens}}.
\]
We replace the activations on edge $e$ at Mia's prompt positions with those from Tom's prompt, and evaluate the log-likelihood of both clean reasoning steps: ``Mia starts with $3\times4=12$ stickers'' and ``After giving away 5, she has $12-5=7$ stickers.'' This asks how strongly $e$ supports the clean reasoning trace through information carried at the prompt positions. 

\medskip
\noindent\textbf{(2) Step-to-next-step: an intermediate result supports the next step.}
\[
\underbrace{\textcolor{examplesource}{h_1}\ \leftarrow\ \textcolor{exampledonor}{h_1^{\mathrm{cf}}}}_{\text{source activation replacement}}
\qquad
\underbrace{\textcolor{exampletarget}{h_2}}_{\text{target tokens}}.
\]
We replace the activations on $e$ at \textcolor{examplesource}{``Mia starts with $3\times4=12$ stickers''} with those from \textcolor{exampledonor}{``Tom starts with $2\times8=16$ marbles.''} Only the immediately following clean step, \textcolor{exampletarget}{``After giving away 5, she has $12-5=7$ stickers,''} contributes to the log-likelihood. This measures how replacing the activations on $e$ at the first step's positions changes the log-likelihood of the next step. For a longer trace, the same construction uses any eligible adjacent pair $(h_k,h_{k+1})$, with only $h_k$ as the source span.

\medskip
\noindent\textbf{(3) Reasoning-to-answer: the complete trace supports the final answer.}
\[
\underbrace{\textcolor{examplesource}{(h_1,h_2)}\ \leftarrow\ \textcolor{exampledonor}{(h_1^{\mathrm{cf}},h_2^{\mathrm{cf}})}}_{\text{source activation replacement}}
\qquad
\underbrace{\textcolor{exampletarget}{a}}_{\text{target tokens}}.
\]
We replace the activations on $e$ across the entire clean reasoning trace with those from the counterfactual trace, which concludes that Tom has 13 marbles. The target remains the clean answer, ``The answer is 7.'' Thus, the score measures how much the clean reasoning activations on $e$ support this answer; the counterfactual answer $a^{\mathrm{cf}}$ is never used as the target.

\medskip
\noindent\textbf{From span replacement to edge attribution.}
For each mode, the clean and intervened runs use the same input tokens and the same clean target labels. Only the contribution of the selected edge at the source positions is overwritten, and subsequent computations propagate this intervention normally. The ground-truth attribution score of an edge is the expected decrease in average target-token log-likelihood caused by patching that edge, as defined in Eq.~\eqref{eq:eap_score}. A positive attribution score means that the replacement reduces the likelihood of the clean target. EAP-IG approximates this attribution by using the embedding interpolation in Eq.~\eqref{eq:eap_ig_score}, with the clean target labels fixed along the path. Averaging over discovery pairs yields $\widehat{s}_{M,e}^r$. We then select the $K_{\mathrm{eg}}$ edges with the largest $|\widehat{s}_{M,e}^r|$ for each mode and take their union. This procedure is performed independently for $\mathcal{F}_{\mathrm T}$ and $\mathcal{F}_{\mathrm S}$.

\FloatBarrier

\section{Theoretical Analyses}
\label{app:theory_proofs}

RCD minimizes the effect discrepancy between circuits discovered by EAP-IG with a finite sample, whereas its target is the population effect mismatch between the ground-truth reasoning circuits of $\mathcal{F}_{\mathrm T}$ and $\mathcal{F}_{\mathrm S}$. We bridge this gap by first establishing the circuit recovery theorem and then providing the upper bound for the population risk. In the following, we first define the ground-truth reasoning circuit of a given model in Definition~\ref{def:ground_truth_circuit}. In this definition, the ground-truth circuit is determined by the attribution scores obtained via exact single-edge interventions.

\begin{definition}[\textbf{Ground-Truth Reasoning Circuit}]
\label{def:ground_truth_circuit}
For $1\le K_{\mathrm{eg}}<E_M$, the ground-truth reasoning circuit of $\mathcal{F}_M$ is defined as
\begin{equation}
    C_M^{\star}:=\bigcup_{r\in\mathcal R} C_M^r,~
    C_M^r\in\operatorname*{arg\,max}_{\substack{C\subseteq\mathcal E_M\\ |C|=K_{\mathrm{eg}}}}
    \sum_{e\in C}|s_{M,e}^r|,
\end{equation}
where $s_{M,e}^r$ is given by Eq.~\eqref{eq:eap_score} for mode $r$.
\end{definition}
It remains to show when the EAP-IG method recovers $C_M^{\star}$. To this end, we consider Eq.~\eqref{eq:eap_ig_score} instantiated for mode $r$, with $\operatorname{LL}_M$ evaluated on the corresponding target span. For $e=(u_e,v_e)$ and a discovery pair $(X,X^{\mathrm{cf}})$, we define the exact single-edge path as $\mathbf{Z}_{M,u_e}^{\mathrm{out},(\alpha)}:=(1-\alpha)\mathbf{Z}^{\mathrm{out}}_{M,u_e}(X^{\mathrm{cf}})+\alpha\mathbf{Z}^{\mathrm{out}}_{M,u_e}(X),\alpha\in [0,1]$. Let $\mathbf{G}_{M,e}^r(\alpha),\widetilde{\mathbf{G}}_{M,e}^r(\alpha)\in\mathbb{R}^{|X|\times d_M}$ denote the gradients of $\operatorname{LL}_M$ with respect to $\mathbf{Z}^{\mathrm{in}}_{M,v_e}$ along the exact single-edge path and the shared path with input embedding $\mathbf E_M^{(\alpha)}(X,X^{\mathrm{cf}})$, respectively. To derive the main theorems, we further require the following assumption.

\begin{assumption}[\textbf{Boundedness}]
There exist $\overline Z_M,G_M,H_M,\kappa_M>0$ such that $\forall\,r\in\mathcal R$, $e\in\mathcal E_M$, $C\subseteq\mathcal E_M$, and $\alpha,\alpha'\in[0,1]$, $\max\{\|\mathbf{Z}^{\mathrm{out}}_{M,u_e}(\cdot)\|_2,\allowbreak\|\boldsymbol{z}_{M,t}(C;\cdot,\rho)\|_2\}\le\overline Z_M$, $\max\{\|\mathbf{G}_{M,e}^r(\alpha)\|_2,\allowbreak\|\widetilde{\mathbf{G}}_{M,e}^r(\alpha)\|_2\}\le G_M$, $\|\widetilde{\mathbf{G}}_{M,e}^r(\alpha)-\mathbf{G}_{M,e}^r(\alpha)\|_2\le\kappa_M$, and $\|\widetilde{\mathbf{G}}_{M,e}^r(\alpha)-\widetilde{\mathbf{G}}_{M,e}^r(\alpha')\|_2\le H_M|\alpha-\alpha'|$.
\label{assum:boundedness}
\end{assumption}

For each mode $r\in\mathcal R$, we define the boundary margin of $C_M^r$ as $\gamma_{M,r}:=\min_{e\in C_M^r}|s_{M,e}^r|-\max_{e\notin C_M^r}|s_{M,e}^r|$. Based on Assumption~\ref{assum:boundedness}, we derive the guarantee of exact circuit recovery in Theorem~\ref{thm:exact_circuit_recovery}.

\begin{theorem}[\textbf{Exact Circuit Recovery of EAP-IG}]
\label{thm:exact_circuit_recovery}
Under Assumption~\ref{assum:boundedness}, for $M\in \{\mathrm{T},\mathrm{S}\}$, suppose that
$\underline{\gamma}_M:=\min_{r\in\mathcal R}(\gamma_{M,r}-4\overline Z_M\kappa_M)>0$.
If~$m>\frac{4\overline Z_MH_M}{\underline{\gamma}_M}$ and $n>\frac{128\overline Z_M^2G_M^2\log(2E_M|\mathcal R|/\delta)}{\underline{\gamma}_M^{\,2}}$,
then~\mbox{$\Pr(\widehat C_M=C_M^{\star})\ge1-\delta$} for every~$\delta\in(0,1)$.
\end{theorem}

Theorem~\ref{thm:exact_circuit_recovery} ensures that EAP-IG recovers $C_M^*$ with high probability when every mode has sufficient score separation and the number of discovery examples $n$ and the number of interpolation points $m$ are sufficiently large. Based on this theorem, we next show in Theorem~\ref{thm:ground_truth_alignment} that the empirical effect alignment over the discovered circuit via EAP-IG generalizes to the population risk defined over circuit $C^*_M$, namely
\begin{equation}
    \begin{aligned}
    &R_{\mathrm{GT}}(\boldsymbol{\theta}_{\mathrm S};\rho)
    =\mathbb E_X\!\Bigl[
    1/|\mathcal H(X)|
      \sum_{t\in\mathcal H(X)} \\
      \quad &\left\|\boldsymbol{\Delta}_{\mathrm T,t}(C_{\mathrm T}^{\star};X,\rho)
      -\boldsymbol{\Delta}_{\mathrm S,t}(C_{\mathrm S}^{\star};X,\rho)\right\|_2
    \Bigr].
\end{aligned}
\end{equation}
Here, $\mathcal H(X)$ denotes the index set of high-entropy response tokens selected for $X$ according to the predictive entropy of $\mathcal{F}_{\mathrm T}$, analogously to $\mathcal H^i$ in Eq.~\eqref{eq:rcd_loss}.

\begin{theorem}[\textbf{Effect Alignment of Ground-truth Circuits}]
\label{thm:ground_truth_alignment}
Under Assumption~\ref{assum:boundedness}, for each $M\in\{\mathrm T,\mathrm S\}$ and $r\in\mathcal R$, let $a_{M,r}:=\gamma_{M,r}/2-2\overline Z_M\kappa_M-\overline Z_MH_M/m$. Suppose $a_{M,r}>0, \forall \,r\,\in\mathcal R$. Then, for every $\delta\in(0,1)$, with probability at least $1-\delta$, it holds that
\begin{equation}
    \begin{aligned}
        &R_{\mathrm{GT}}(\boldsymbol{\theta}_{\mathrm S};\rho)\le\mathcal L_{\mathrm{RCD}}(\boldsymbol{\theta}_{\mathrm S};\rho)  \\
        &{}+2(\overline Z_{\mathrm T}\!+\!\overline Z_{\mathrm S})\sqrt{\frac{\log(2/\delta)}{2N}} +\tfrac{4}{\delta}\bigl(\overline Z_{\mathrm T}\pi_{\mathrm T}+\overline Z_{\mathrm S}\pi_{\mathrm S}\bigr), 
    \end{aligned}
    \label{eq:ground_truth_alignment_bound}
\end{equation}
where, for each $M\in\{\mathrm T,\mathrm S\}$, $\pi_M:=\sum_{r\in\mathcal R}2E_M\exp[-na_{M,r}^2/(8\overline Z_M^2G_M^2)]$ is an upper bound on the probability that the discovered circuit for $\mathcal{F}_M$ differs from $C_M^{\star}$.
\end{theorem}

Theorem~\ref{thm:ground_truth_alignment} decomposes the population risk with ground-truth circuits into the proposed RCD loss in Eq.~\eqref{eq:rcd_loss}, an $O(N^{-1/2})$ generalization gap, and a recovery term that decays exponentially with the number of discovery examples $n$. Therefore, the predictive effects of the ground-truth circuits can be aligned when RCD loss is small and both the discovery and alignment sample sizes are large.

We now prove Theorems~\ref{thm:exact_circuit_recovery} and~\ref{thm:ground_truth_alignment}. Specifically, in Sections~\ref{app:recovery_lemmas}--\ref{app:recovery_proof}, we derive bounds on the attribution error terms induced by EAP-IG and then provide the circuit recovery guarantee in Theorem~\ref{thm:exact_circuit_recovery}. Additionally, in Sections~\ref{app:alignment_lemmas}--\ref{app:alignment_proof}, we use this guarantee to bound the population discrepancy in predictive effects between the ground-truth circuits and then prove Theorem~\ref{thm:ground_truth_alignment}.

\subsection{Useful Lemmas for Circuit Recovery with EAP-IG}
\label{app:recovery_lemmas}

In the following, without loss of generality, we fix a model $\mathcal{F}_M$, $M\in\{\mathrm T,\mathrm S\}$, and a mode $r\in\mathcal R$. We use $n$ independent and identically distributed (IID) pairs of examples to conduct the circuit discovery process, and the number of interpolation points in the EAP-IG method is defined as $m$. We also leave the source-position mask of each mode implicit below, as masking activation differences and gradients does not increase their norms and preserves the subsequent bounds under Assumption~\ref{assum:boundedness}.

Throughout these proofs, the norm of an activation or gradient matrix is the Euclidean norm of its vectorization. Specifically, for $\mathbf{A}\in\mathbb R^{p\times q}$, we write $\|\mathbf{A}\|_2:=\|\operatorname{vec}(\mathbf{A})\|_2=(\sum_{i=1}^{p}\sum_{j=1}^{q}A_{ij}^{2})^{1/2}$, which equals its Frobenius norm. For $\mathbf{B}\in\mathbb R^{p\times q}$, the corresponding inner product is $\langle\mathbf{A},\mathbf{B}\rangle=\sum_{i,j}A_{ij}B_{ij}$.

We first explain the sources of estimation error in circuit discovery with EAP-IG. Specifically, evaluating the exact single-edge interventions in Eq.~\eqref{eq:eap_score} requires a separate intervened forward pass for each candidate edge $e$, which is expensive when $E_M=|\mathcal E_M|$ is large. EAP-IG reduces this cost by using the shared input embedding $\mathbf E_M^{(\alpha)}(X,X^{\mathrm{cf}})=(1-\alpha)\mathbf E_M(X^{\mathrm{cf}})+\alpha\mathbf E_M(X)$, with $\alpha\in[0,1]$. Here, ``shared input'' means that all edge contributions are estimated with the same interpolated input at a given $\alpha$. One forward and backward pass at this input supplies gradients with respect to the target-node inputs for all candidate edges. Combining these gradients with the cached activation differences $\mathbf{D}_{M,e}$ gives all edge contributions at a certain interpolation point. Averaging them over $\alpha=j/m$, $j=1,\ldots,m$, gives the estimates of attribution scores for a single discovery pair. This reduces computational cost, and the resulting error between the estimated attribution score and the ground-truth attribution score is quantified in the lemmas below.

The shared embedding path differs from the exact single-edge path, which interpolates only the contribution transmitted along $e$, because interpolating the input embedding changes activations throughout the network. Consequently, the target-node gradient $\widetilde{\mathbf{G}}_{M,e}^r(\alpha)$ on the shared path can differ from $\mathbf{G}_{M,e}^r(\alpha)$ on the exact path. Assumption~\ref{assum:boundedness} controls this discrepancy through $\|\widetilde{\mathbf{G}}_{M,e}^r(\alpha)-\mathbf{G}_{M,e}^r(\alpha)\|_2\le\kappa_M$.

For brevity, we omit $(X, X^{\mathrm{cf}})$ from the notation. We define the exact pointwise attribution score and its counterpart with shared input as
\begin{equation}
    \begin{gathered}
    \phi_{M,e}^r(\alpha)
    :=\left\langle \mathbf{D}_{M,e},\mathbf{G}_{M,e}^r(\alpha)\right\rangle \\
    \text{and}\;
    \widetilde\phi_{M,e}^r(\alpha)
    :=\left\langle \mathbf{D}_{M,e},\widetilde{\mathbf{G}}_{M,e}^r(\alpha)\right\rangle,
    \end{gathered}
    \label{eq:appendix_pointwise_attributions}
\end{equation}
respectively. Here, $\mathbf{D}_{M,e}(X,X^{\mathrm{cf}})\in\mathbb R^{|X|\times d_M}$ denotes the activation difference with the source-position mask understood as above. For pair $i$, we write $\mathbf{D}_{M,e}^{i}=\mathbf{D}_{M,e}(X_i,X_i^{\mathrm{cf}})$ as in Eq.~\eqref{eq:eap_ig_score}.
The fundamental theorem of calculus gives
$s_{M,e}^r=\mathbb E\int_0^1\phi_{M,e}^r(\alpha)d\alpha$.
We also write
$\widetilde s_{M,e}^r:=\mathbb E\int_0^1\widetilde\phi_{M,e}^r(\alpha)d\alpha$
for the corresponding population score with shared input.

The following lemmas separate three sources of estimation error, namely,  (a) replacing the exact single-edge path with the shared embedding path; (b) approximating the path integral with $m$ interpolation points; and (c) estimating the population expectation from $n$ IID discovery pairs of examples. The first two error terms contribute bounds of $2\overline Z_M\kappa_M$ and $\overline Z_MH_M/m$, respectively, while the third is controlled by concentration. Increasing $m$ reduces the integration error but does not, in general, eliminate the error from using the shared path.

\begin{lemma}[\textbf{Boundedness of activation difference}]
\label{lem:appendix_activation_difference}
Under Assumption~\ref{assum:boundedness}, every candidate edge $e$ satisfies
\begin{equation}
    \|\mathbf{D}_{M,e}(X,X^{\mathrm{cf}})\|_2\le2\overline Z_M
    \label{eq:appendix_activation_difference}
\end{equation}
for every pair of discovery examples $(X,X^{\mathrm{cf}})$.
\end{lemma}

\begin{proof}
Assumption~\ref{assum:boundedness} gives $\|\mathbf{Z}^{\mathrm{out}}_{M,u_e}(X)\|_2\le\overline Z_M$ and $\|\mathbf{Z}^{\mathrm{out}}_{M,u_e}(X^{\mathrm{cf}})\|_2\le\overline Z_M$. By the definition of $\mathbf{D}_{M,e}$ and the triangle inequality, we obtain
\begin{equation}
    \begin{aligned}
        \|\mathbf{D}_{M,e}\|_2 &\le\|\mathbf{Z}^{\mathrm{out}}_{M,u_e}(X)\|_2 +\|\mathbf{Z}^{\mathrm{out}}_{M,u_e}(X^{\mathrm{cf}})\|_2\\
         &\le 2\overline Z_M.
    \end{aligned}
\end{equation}
This completes the proof.
\end{proof}

\begin{lemma}[\textbf{Boundedness of Attribution integrand and shared-input approximation error}]
\label{lem:appendix_attribution_bounds}
Under Assumption~\ref{assum:boundedness}, for every candidate edge $e$ and all $\alpha,\alpha'\in[0,1]$, we have 
\begin{equation}
    \thickmuskip=3mu
    \begin{aligned}
        &\max\!\left\{|\phi_{M,e}^r(\alpha)|, |\widetilde\phi_{M,e}^r(\alpha)|\right\} \le 2\overline Z_MG_M, \\
        &|\widetilde\phi_{M,e}^r(\alpha)-\phi_{M,e}^r(\alpha)| \le 2\overline Z_M\kappa_M, \\
        &|\widetilde\phi_{M,e}^r(\alpha)-\widetilde\phi_{M,e}^r(\alpha')| \le 2\overline Z_MH_M|\alpha-\alpha'|.
    \end{aligned}
    \label{eq:appendix_attribution_bounds}
\end{equation}
Consequently, it also holds that
$|\widetilde s_{M,e}^r-s_{M,e}^r|
\le2\overline Z_M\kappa_M$.
\end{lemma}

\begin{proof}
We use the following three conditions from Assumption~\ref{assum:boundedness}, which are valid for every edge $e$ and all $\alpha,\alpha'\in[0,1]$:
\begin{equation}
    \begin{aligned}
        &\max\!\left\{\|\mathbf{G}_{M,e}^r(\alpha)\|_2, \|\widetilde{\mathbf{G}}_{M,e}^r(\alpha)\|_2\right\}\le G_M, \\
        &\|\widetilde{\mathbf{G}}_{M,e}^r(\alpha)-\mathbf{G}_{M,e}^r(\alpha)\|_2\le\kappa_M, \\
        &\|\widetilde{\mathbf{G}}_{M,e}^r(\alpha)-\widetilde{\mathbf{G}}_{M,e}^r(\alpha')\|_2\le H_M|\alpha-\alpha'|.
    \end{aligned}
    \label{eq:appendix_gradient_conditions}
\end{equation}
Combining each condition with $\|\mathbf{D}_{M,e}\|_2\le2\overline Z_M$ from Lemma~\ref{lem:appendix_activation_difference}, we apply the Cauchy--Schwarz inequality to obtain the three corresponding bounds in Eq.~\eqref{eq:appendix_attribution_bounds}. Finally, we integrate the approximation error over $\alpha$ and take the expectation to obtain
\begin{equation}
    \begin{aligned}
        |\widetilde s_{M,e}^r-s_{M,e}^r| &\le\mathbb E\int_0^1 |\widetilde\phi_{M,e}^r(\alpha)- \phi_{M,e}^r(\alpha)|d\alpha \\
        &\le 2\overline Z_M\kappa_M.
    \end{aligned}
\end{equation}
This completes the proof.
\end{proof}

\begin{lemma}[\textbf{Discretization error between the EAP-IG estimate and the shared-input integral}]
\label{lem:appendix_riemann}
Under Assumption~\ref{assum:boundedness}, for an integer $m\ge1$, we define the EAP-IG estimate with $m$ interpolation points for each pair of examples $(X,X^{\mathrm{cf}})$ as $Z_{M,e}^{(r,m)}(X,X^{\mathrm{cf}})$, given by
$
    Z_{M,e}^{(r,m)}(X,X^{\mathrm{cf}})
    :=\frac{1}{m}\sum_{j=1}^{m}
    \widetilde\phi_{M,e}^r\!\left(\frac{j}{m}\right).
    \label{eq:appendix_per_pair_estimate}
$
Then we have $|Z_{M,e}^{(r,m)}|\le2\overline Z_MG_M$ and
\begin{equation}
    \left|Z_{M,e}^{(r,m)}-
    \int_0^1\widetilde\phi_{M,e}^r(\alpha)d\alpha\right|
    \le\frac{\overline Z_MH_M}{m}.
    \label{eq:appendix_riemann_error}
\end{equation}
\end{lemma}

\begin{proof}
We first obtain the magnitude bound via Eq.~\eqref{eq:appendix_attribution_bounds}, which gives $|\widetilde\phi_{M,e}^r(\alpha)|\le2\overline Z_MG_M$. Next, to bound the discretization error, we set $I_j=[(j-1)/m,j/m]$. The condition $\|\widetilde{\mathbf{G}}_{M,e}^r(\alpha)-\widetilde{\mathbf{G}}_{M,e}^r(\alpha')\|_2\le H_M|\alpha-\alpha'|$ in Assumption~\ref{assum:boundedness} yields $|\widetilde\phi_{M,e}^r(\alpha)-\widetilde\phi_{M,e}^r(\alpha')|\le2\overline Z_MH_M|\alpha-\alpha'|$. Applying this bound on each interval $I_j$, we obtain
\begin{equation}
    \begin{aligned}
        &\left|Z_{M,e}^{(r,m)}- \int_0^1\widetilde\phi_{M,e}^r(\alpha)d\alpha\right|  \\
        &\le\sum_{j=1}^{m}\int_{I_j}2\overline Z_MH_M\left(\frac{j}{m}-\alpha\right)d\alpha =\frac{\overline Z_MH_M}{m}.
    \end{aligned}
\end{equation}
This completes the proof.
\end{proof}

\begin{lemma}[\textbf{Uniform concentration of EAP-IG estimates across edges}]
\label{lem:appendix_uniform_concentration}
Under Assumption~\ref{assum:boundedness}, for $n$ IID pairs of discovery examples, if we have $\overline Z_MG_M>0$, then for every $t>0$, it holds that
\begin{gather}
    \Pr\!\bigl( \max_{e\in\mathcal E_M}\!\bigl| \tfrac1{n}\sum_{i=1}^{n}Z_{M,e}^{(r,m)}(X_i,X_i^{\mathrm{cf}}) -\mathbb E Z_{M,e}^{(r,m)}\bigr|\ge t\bigr) \notag \\
    \le2E_M\exp\!\left(-\frac{nt^2}{8\overline Z_M^2G_M^2}\right). \label{eq:appendix_uniform_concentration}
\end{gather}
When $\overline Z_MG_M=0$, the sampling deviation is exactly zero.
\end{lemma}

\begin{proof}
Lemma~\ref{lem:appendix_riemann} shows that
$Z_{M,e}^{(r,m)}\in[-2\overline Z_MG_M,2\overline Z_MG_M]$.
For a fixed edge $e$, the $n$ IID discovery pairs yield $n$ IID estimates, one per pair. Therefore, for $\overline Z_MG_M>0$ and $t>0$, Hoeffding's inequality yields
\begingroup
\renewcommand{\mintagsep}{1pt}
\begin{gather}
    \Pr\!\left(\left| \frac1{n}\sum_{i=1}^{n}Z_{M,e}^{(r,m)}(X_i,X_i^{\mathrm{cf}}) -\mathbb E Z_{M,e}^{(r,m)}\right|\ge t\right) \notag \\
    \thickmuskip=2mu \le2\exp\!( -\tfrac{2n^2t^2}{n(4\overline Z_MG_M)^2}) =2\exp\!(-\tfrac{nt^2}{8\overline Z_M^2G_M^2}).
\end{gather}
\endgroup
Next, we take a union bound over the $E_M$ candidate edges to obtain
Eq.~\eqref{eq:appendix_uniform_concentration}. If
$\overline Z_MG_M=0$, Lemma~\ref{lem:appendix_riemann} instead gives
$Z_{M,e}^{(r,m)}=0$ for every edge, proving the remaining case.
\end{proof}

\begin{lemma}[\textbf{Uniform error bound on attribution scores of EAP-IG}]
\label{lem:appendix_uniform_score}
For any $\delta\in(0,1)$, we define
\begin{equation}
    \begin{aligned}
        &\varepsilon_M(n,m,\delta) :=2\overline Z_M\kappa_M+\frac{\overline Z_MH_M}{m} \\
        &\quad {}+2\overline Z_MG_M\sqrt{\frac{2\log(2E_M/\delta)}{n}}.
    \end{aligned}
    \label{eq:appendix_score_radius}
\end{equation}
Under Assumption~\ref{assum:boundedness}, for $n$ IID discovery pairs, it holds that
\begin{equation}
        \Pr\!\Bigl( \max_{e\in\mathcal E_M} |\widehat s_{M,e}^r-s_{M,e}^r| \le\varepsilon_M(n,m,\delta)\Bigr) \ge1-\delta.
    \label{eq:appendix_uniform_score_error}
\end{equation}
\end{lemma}

\begin{proof}
By Eq.~\eqref{eq:eap_ig_score}, we have
$\widehat s_{M,e}^r=n^{-1}\sum_{i=1}^{n}
Z_{M,e}^{(r,m)}(X_i,X_i^{\mathrm{cf}})$.
For each edge, we add and subtract
$\mathbb E Z_{M,e}^{(r,m)}$ and $\widetilde s_{M,e}^r$ to obtain
\begin{gather}
    |\widehat s_{M,e}^r-s_{M,e}^r| \le\Bigl|\frac1{n}\sum_{i=1}^{n}Z_{M,e}^{(r,m)}(X_i,X_i^{\mathrm{cf}}) \label{eq:appendix_score_decomposition} \\
    {}-\mathbb E Z_{M,e}^{(r,m)}\Bigr|\! +\left|\mathbb E Z_{M,e}^{(r,m)}-\widetilde s_{M,e}^r\right|\! +|\widetilde s_{M,e}^r-s_{M,e}^r|. \notag
\end{gather}
We next use Lemmas~\ref{lem:appendix_attribution_bounds} and~\ref{lem:appendix_riemann} to bound the sum of the last two terms by
$\overline Z_MH_M/m+2\overline Z_M\kappa_M$.
For the sampling term, if $\overline Z_MG_M=0$, Lemma~\ref{lem:appendix_uniform_concentration} ensures that it is zero. Otherwise, we set $t=2\overline Z_MG_M
\sqrt{2\log(2E_M/\delta)/n}$ in Lemma~\ref{lem:appendix_uniform_concentration} to obtain a uniform bound with probability at least $1-\delta$. Finally, we substitute these bounds into Eq.~\eqref{eq:appendix_score_decomposition} to establish the claim in both cases.
This completes the proof.
\end{proof}

\subsection{Proof of Theorem~\ref{thm:exact_circuit_recovery}}
\label{app:recovery_proof}

\begin{proof}
We fix $M\in\{\mathrm T,\mathrm S\}$ and $\delta\in(0,1)$ and consider $n$ IID discovery pairs. For each mode $r$, $C_M^r$ denotes the set of $K_{\mathrm{eg}}$ edges with the largest absolute population scores $|s_{M,e}^r|$, whereas $\widehat C_M^r$ uses the estimated scores. Therefore, $|C_M^r|=|\widehat C_M^r|=K_{\mathrm{eg}}$, with $1\le K_{\mathrm{eg}}<E_M$. By Definition~\ref{def:ground_truth_circuit} and the margin condition in Theorem~\ref{thm:exact_circuit_recovery}, we have
\begin{equation}
    \begin{gathered}
    \gamma_{M,r}:=\min_{e\in C_M^r}|s_{M,e}^r|
    -\max_{e\notin C_M^r}|s_{M,e}^r|>0 \\
    \text{and}\;
    C_M^{\star}=\bigcup_{r\in\mathcal R}C_M^r.
    \end{gathered}
\end{equation}
Theorem~\ref{thm:exact_circuit_recovery} further requires the adjusted margin $\underline{\gamma}_M:=\min_{r\in\mathcal R}(\gamma_{M,r}-4\overline Z_M\kappa_M)>0$. For the number of interpolation points $m$ and the number of discovery pairs $n$, we have
$m>\nobreak4\overline Z_MH_M/\underline{\gamma}_M$ and
$n>\nobreak128\overline Z_M^2G_M^2\log(2E_M|\mathcal R|/\delta)/\underline{\gamma}_M^{\,2}$, respectively.
We first set $\eta:=\delta/|\mathcal R|\in(0,1)$ to control the failure probability for each transition mode $r$. Since $\log(2E_M/\eta)=\log(2E_M|\mathcal R|/\delta)$, the two conditions above imply
$2\overline Z_MH_M/m<\underline{\gamma}_M/2$ and
$4\overline Z_MG_M\sqrt{2\log(2E_M/\eta)/n}<\nobreak\underline{\gamma}_M/2$, respectively.
The second term is zero when $\overline Z_MG_M=0$. Substituting these two bounds into Eq.~\eqref{eq:appendix_score_radius} gives
\begin{equation}
    2\varepsilon_M(n,m,\eta)
    <4\overline Z_M\kappa_M+\underline{\gamma}_M
    \le\gamma_{M,r}.
    \label{eq:appendix_margin_dominates_error}
\end{equation}
Next, we show that this error bound preserves the top-$K_{\mathrm{eg}}$ selection. By Lemma~\ref{lem:appendix_uniform_score}, the event $\max_{e\in\mathcal E_M}|\widehat s_{M,e}^r-s_{M,e}^r|\le\varepsilon_M(n,m,\eta)$ has probability at least $1-\eta$. On this event, the reverse triangle inequality gives
$\bigl||\widehat s_{M,e}^r|-|s_{M,e}^r|\bigr|
\le\varepsilon_M(n,m,\eta)$ for every edge. As a result, for every
$e\in C_M^r$ and $f\notin C_M^r$, we obtain
\begin{flalign}
    &|\widehat s_{M,e}^r|-|\widehat s_{M,f}^r| \ge |s_{M,e}^r|-|s_{M,f}^r| &&\label{eq:appendix_order_preservation} \\
    &\mathord{-}2\varepsilon_M(n,m,\eta) \ge\gamma_{M,r}-2\varepsilon_M(n,m,\eta)>0. &&\notag
\end{flalign}
The sets $C_M^r$ and $\widehat C_M^r$ contain the $K_{\mathrm{eg}}$ edges with the largest values of $|s_{M,e}^r|$ and $|\widehat{s}_{M,e}^r|$, respectively. Consequently, no edge crosses the top-$K_{\mathrm{eg}}$ boundary, and
$\widehat C_M^r=C_M^r$ with probability at least $1-\eta$.
Finally, we apply this result to every mode and take a union bound to obtain simultaneous mode recovery with probability at least $1-|\mathcal R|\eta=1-\delta$. On this event, it follows from Definition~\ref{def:ground_truth_circuit} that
\begin{equation}
    \widehat C_M=\bigcup_{r\in\mathcal R}\widehat C_M^r
    =\bigcup_{r\in\mathcal R}C_M^r=C_M^{\star}.
\end{equation}
This completes the proof.
\end{proof}

\subsection{Useful Lemmas for Effect Alignment between Ground-Truth Reasoning Circuits}
\label{app:alignment_lemmas}

In this section, we use $C_M^{\star}$ and $\widehat C_M$ to denote the ground-truth circuit and the discovered circuit, respectively, and we keep their edge sets fixed when evaluating circuit effects. Predictive effects are evaluated at fixed teacher and student checkpoints and a fixed attenuation scale $\rho\in[0,1]$. Additionally, the $N\ge1$ alignment examples are IID and independent of training, model selection, and circuit discovery. We omit $\boldsymbol{\theta}_{\mathrm S}$ inside circuit effects indexed by $\mathrm S$ when it is clear from context.

For the generalization analysis, high-entropy response tokens are selected separately for each example. Specifically, $\mathcal H(X)$ contains the $k(X)$ response positions with the highest predictive entropy under the fixed teacher, where $1\le k(X)\le|\mathcal T(X)|$ is a deterministic function of $X$ alone and ties are resolved by a fixed rule. Consequently, $\mathcal H(X)$ does not depend on other alignment examples. This per-example selection convention is used in the proof, and the training algorithm allocates its token budget within each mini-batch. Here, $\mathcal L_{\mathrm{RCD}}$ denotes the empirical average of Eq.~\eqref{eq:rcd_loss} over all $N$ alignment examples, with $\mathcal H^i=\mathcal H(X^i)$.

\begin{lemma}[\textbf{Failure probability for model-inherent circuit recovery}]
\label{lem:appendix_recovery_probability}
Under Assumption~\ref{assum:boundedness}, let
$a_{M,r}=\gamma_{M,r}/2-2\overline Z_M\kappa_M-
\overline Z_MH_M/m>0$ and define
\begin{equation}
    \pi_{M,r}:=2E_M\exp\!\left(
    -\frac{na_{M,r}^2}{8\overline Z_M^2G_M^2}\right).
    \label{eq:appendix_mode_failure_probability}
\end{equation}
Then
$\Pr(\widehat C_M^r\ne C_M^r)\le \pi_{M,r}$.
Moreover, defining $\pi_M:=\sum_{r\in\mathcal R}\pi_{M,r}$, we have
\begin{equation}
    \Pr(\widehat C_M\ne C_M^{\star})\le \pi_M.
    \label{eq:appendix_union_failure_probability}
\end{equation}
\end{lemma}

\begin{proof}
We first bound the failure probability for an individual mode. If the empirical top-$K_{\mathrm{eg}}$ set differs from its population counterpart, the ordering argument in Eq.~\eqref{eq:appendix_order_preservation} implies
$\max_e|\widehat s_{M,e}^r-s_{M,e}^r|
\ge\gamma_{M,r}/2$.
The condition $a_{M,r}=\gamma_{M,r}/2-2\overline Z_M\kappa_M-\overline Z_MH_M/m>0$ ensures that the deterministic error bound $2\overline Z_M\kappa_M+\overline Z_MH_M/m$ is strictly smaller than $\gamma_{M,r}/2$. It also implies $\gamma_{M,r}>0$. Therefore, Lemma~\ref{lem:appendix_attribution_bounds} implies $\overline Z_MG_M>0$, since otherwise every population score and the margin would be zero.
By the decomposition in Eq.~\eqref{eq:appendix_score_decomposition} and the two deterministic bounds in Lemmas~\ref{lem:appendix_attribution_bounds} and~\ref{lem:appendix_riemann}, we derive that the event of a recovery failure is contained in the following event:
\begin{equation}
    \Bigl\{\max_e\Bigl|
    \frac1{n}\sum_{i=1}^{n}Z_{M,e}^{(r,m)}(X_i,X_i^{\mathrm{cf}})
    -\mathbb E Z_{M,e}^{(r,m)}\Bigr|\ge a_{M,r}\Bigr\}.
\end{equation}
We therefore substitute $t=a_{M,r}$ into
Eq.~\eqref{eq:appendix_uniform_concentration} to establish the first claim.
Next, we consider recovery of the union of the mode-specific circuits. If every mode-specific circuit is recovered, Definition~\ref{def:ground_truth_circuit} gives
$\widehat C_M=C_M^{\star}$. Therefore,
$\{\widehat C_M\ne C_M^{\star}\}\subseteq
\bigcup_{r\in\mathcal R}\{\widehat C_M^r\ne C_M^r\}$,
and we apply a union bound to obtain Eq.~\eqref{eq:appendix_union_failure_probability}.
This completes the proof.
\end{proof}

\begin{lemma}[\textbf{Discrepancy of predictive effects between circuits of the same model}]
\label{lem:appendix_effect_discrepancy}
For a fixed attenuation scale $\rho\in[0,1]$, let $\boldsymbol{z}_{M,t}(C;X,\rho)$ denote the output-logit vector obtained by jointly attenuating all edges in $C$ at scale $\rho$, so
$\boldsymbol{\Delta}_{M,t}(C;X,\rho)=\boldsymbol{z}_{M,t}(\varnothing;X,\rho)-
\boldsymbol{z}_{M,t}(C;X,\rho)$. Under Assumption~\ref{assum:boundedness}, for any circuits $C,C'$, input $X$, and selected position $t$,
\begingroup
\renewcommand{\mintagsep}{1pt}
\thickmuskip=2mu\medmuskip=2mu\thinmuskip=1mu
\begin{gather}
    \|\boldsymbol{\Delta}_{M,t}\!(C;X,\rho)-\boldsymbol{\Delta}_{M,t}\!(C';X,\rho)\|_2 \le2\overline Z_M. \label{eq:appendix_effect_discrepancy_bound}
\end{gather}
\endgroup
\end{lemma}

\begin{proof}
The clean terms cancel, so
$\thinmuskip=1mu \boldsymbol{\Delta}_{M,t}(C;X,\rho)-
\boldsymbol{\Delta}_{M,t}(C';X,\rho)=\boldsymbol{z}_{M,t}(C';X,\rho)-\boldsymbol{z}_{M,t}(C;X,\rho)$.
Assumption~\ref{assum:boundedness} gives $\|\boldsymbol{z}_{M,t}(C;X,\rho)\|_2\le\overline Z_M$ and $\|\boldsymbol{z}_{M,t}(C';X,\rho)\|_2\le\overline Z_M$. The triangle inequality then gives Eq.~\eqref{eq:appendix_effect_discrepancy_bound}.
This completes the proof.
\end{proof}

\begin{lemma}[\textbf{Upper bound on the population effect alignment risk of discovered circuits}]
\label{lem:appendix_alignment_generalization}
For the discovered circuits $\widehat C_{\mathrm T}$ and $\widehat C_{\mathrm S}$, define the population effect alignment risk as
\begin{equation}
    \begin{aligned}
        &R_{\mathrm{disc}}(\boldsymbol{\theta}_{\mathrm S};\rho):=\mathbb E_X\!\Biggl[ \frac1{|\mathcal H(X)|}\sum_{t\in\mathcal H(X)} \\
        &\|\boldsymbol{\Delta}_{\mathrm T,t}(\widehat C_{\mathrm T};X,\rho) -\boldsymbol{\Delta}_{\mathrm S,t}(\widehat C_{\mathrm S};X,\rho)\|_2 \Biggr].
    \end{aligned}
    \label{eq:appendix_discovered_population_risk}
\end{equation}
Under Assumption~\ref{assum:boundedness}, we fix the teacher model, the student model, and the attenuation scale $\rho\in[0,1]$. Let $\mathcal L_{\mathrm{RCD}}(\boldsymbol{\theta}_{\mathrm S};\rho)$ be the RCD loss over $N$ IID alignment examples, which are independent of the data used for training, model selection, and circuit discovery. Then, for any $\delta\in(0,1)$, with probability at least $1-\delta/2$, it holds that
\begin{equation}
    \begin{aligned}
    R_{\mathrm{disc}}(\boldsymbol{\theta}_{\mathrm S};\rho)
    &\le\mathcal L_{\mathrm{RCD}}(\boldsymbol{\theta}_{\mathrm S};\rho) \\
    &+2(\overline Z_{\mathrm T}+\overline Z_{\mathrm S})
    \sqrt{\frac{\log(2/\delta)}{2N}}.
    \end{aligned}
    \label{eq:appendix_alignment_generalization}
\end{equation}
\end{lemma}

\begin{proof}
Assumption~\ref{assum:boundedness} ensures $\|\boldsymbol{z}_{M,t}(C;X,\rho)\|_2\le\overline Z_M$ for every $C\subseteq\mathcal E_M$, including $C=\varnothing$. By the triangle inequality, we have
$\|\boldsymbol{\Delta}_{M,t}(C;X,\rho)\|_2\le2\overline Z_M$.
Therefore, each per-example average in
Eq.~\eqref{eq:appendix_discovered_population_risk} lies in
$[0,B]$, where $B=2(\overline Z_{\mathrm T}+\overline Z_{\mathrm S})$.
Next, we condition on the discovery samples and the outcomes of training and model selection, so the circuits and checkpoints are fixed. Token selection depends only on each example, making every per-example average the same deterministic function of its own input. Since the alignment examples remain IID under this conditioning, these averages are IID with expectation $R_{\mathrm{disc}}(\boldsymbol{\theta}_{\mathrm S};\rho)$ and empirical mean
$\mathcal L_{\mathrm{RCD}}(\boldsymbol{\theta}_{\mathrm S};\rho)$. The stop-gradient operation does not alter the numerical value of this empirical mean. We then apply the one-sided Hoeffding inequality with failure probability $\delta/2$ to obtain Eq.~\eqref{eq:appendix_alignment_generalization}. Because the conditional bound holds for every realization of the discovery samples and the training and model-selection outcomes, it also holds unconditionally.
This completes the proof.
\end{proof}

\begin{lemma}[\textbf{Effect discrepancy between the discovered circuit and the ground-truth circuit}]
\label{lem:appendix_discovery_effect_error}
For each $M\in\{\mathrm T,\mathrm S\}$, define the population discrepancy as
\begin{equation}
    \begin{aligned}
        &D_M(\rho):=\mathbb E_X\!\Biggl[
        \frac1{|\mathcal H(X)|}\sum_{t\in\mathcal H(X)} \\
        &\|\boldsymbol{\Delta}_{M,t}(C_M^{\star};X,\rho)-
        \boldsymbol{\Delta}_{M,t}(\widehat C_M;X,\rho)\|_2\Biggr].
    \end{aligned}
    \label{eq:appendix_model_discovery_discrepancy}
\end{equation}
Under Assumption~\ref{assum:boundedness}, suppose that $a_{M,r}=\gamma_{M,r}/2-2\overline Z_M\kappa_M-\overline Z_MH_M/m>0$ for both $M\in\{\mathrm T,\mathrm S\}$ and every $r\in\mathcal R$. With $n$ IID discovery pairs for each model, Lemma~\ref{lem:appendix_recovery_probability} then gives
\begin{equation}
    \begin{aligned}
        &\mathbb E[D_M(\rho)] \le0\cdot\Pr(\widehat C_M=C_M^{\star}) \\
        &\quad {}+2\overline Z_M\Pr(\widehat C_M\ne C_M^{\star}) \le2\overline Z_M\pi_M.
    \end{aligned}
    \label{eq:appendix_expected_discovery_effect}
\end{equation}
Consequently, with probability at least $1-\delta/2$,
\begin{equation}
    D_{\mathrm T}(\rho)+D_{\mathrm S}(\rho)
    \le\frac{4}{\delta}\left(
    \overline Z_{\mathrm T}\pi_{\mathrm T}
    +\overline Z_{\mathrm S}\pi_{\mathrm S}\right).
    \label{eq:appendix_discovery_effect_error}
\end{equation}
\end{lemma}

\begin{proof}
On the event $\{\widehat C_M=C_M^{\star}\}$, we have $D_M(\rho)=0$. Otherwise,
Lemma~\ref{lem:appendix_effect_discrepancy} bounds every summand in
Eq.~\eqref{eq:appendix_model_discovery_discrepancy} by
$2\overline Z_M$, and hence $D_M(\rho)\le2\overline Z_M$. Taking expectations over the discovery samples, we obtain
\begingroup
\renewcommand{\mintagsep}{1pt}
\thickmuskip=2mu\medmuskip=2mu\thinmuskip=1mu
\begin{gather}
    \mathbb E\![D_M(\rho)] \le2\overline Z_M\Pr\!(\widehat C_M\ne C_M^{\star}) \le2\overline Z_M\pi_M,
\end{gather}
\endgroup
where the last step uses Eq.~\eqref{eq:appendix_union_failure_probability}. Finally, we sum the expectations for $\mathcal{F}_{\mathrm T}$ and $\mathcal{F}_{\mathrm S}$ and apply Markov's inequality with failure probability $\delta/2$ to obtain Eq.~\eqref{eq:appendix_discovery_effect_error}.
This completes the proof.
\end{proof}

\subsection{Proof of Theorem~\ref{thm:ground_truth_alignment}}
\label{app:alignment_proof}

\begin{proof}
We fix $\delta\in(0,1)$ and $\rho\in[0,1]$ and use the reference circuits and evaluation checkpoints specified in Section~\ref{app:alignment_lemmas}. Each model uses $n$ IID discovery pairs, and the $N$ IID alignment examples are independent of training, model selection, and circuit discovery. Under Assumption~\ref{assum:boundedness}, Theorem~\ref{thm:ground_truth_alignment} further requires
\begin{equation}
    \begin{gathered}
    a_{M,r}:=\frac{\gamma_{M,r}}{2}-2\overline Z_M\kappa_M
    -\frac{\overline Z_MH_M}{m}>0, \\
    \qquad \forall\, M\in\{\mathrm T,\mathrm S\},\,\, r\in\mathcal R.
    \end{gathered}
    \label{eq:appendix_alignment_margin_condition}
\end{equation}
Therefore, the deviation threshold for sampling is positive for every model and every mode, and then the bound on recovery failure is explicitly
\begin{equation}
    \begin{gathered}
    \pi_M:=\sum_{r\in\mathcal R}2E_M
    \exp\!\left(-\frac{na_{M,r}^2}{8\overline Z_M^2G_M^2}\right) \\
    =\sum_{r\in\mathcal R}\pi_{M,r},
    \qquad \forall\, M\in\{\mathrm T,\mathrm S\}.
    \end{gathered}
    \label{eq:appendix_alignment_failure_bound}
\end{equation}
These conditions allow us to apply Lemmas~\ref{lem:appendix_recovery_probability}--\ref{lem:appendix_discovery_effect_error} to both models. Specifically, we first decompose the discrepancy between the effects of ground-truth circuits by using the discovered circuit effects. For every realization of the discovery samples, we apply the triangle inequality to obtain
\begingroup
\renewcommand{\mintagsep}{1pt}
\thickmuskip=2mu\medmuskip=2mu\thinmuskip=1mu
\begin{gather}
    R_{\mathrm{GT}}\!(\boldsymbol{\theta}_{\mathrm S};\rho) \le R_{\mathrm{disc}}\!(\boldsymbol{\theta}_{\mathrm S};\rho)+D_{\mathrm T}\!(\rho)+D_{\mathrm S}\!(\rho). \label{eq:appendix_alignment_triangle}
\end{gather}
\endgroup
Specifically, we insert the two discovered-circuit effects between the ground-truth effects of $\mathcal{F}_{\mathrm T}$ and $\mathcal{F}_{\mathrm S}$, apply the inequality pointwise, and then average over selected positions and $X$.

Next, we use Lemma~\ref{lem:appendix_alignment_generalization} to bound the first term on the right-hand side of Eq.~\eqref{eq:appendix_alignment_triangle} with failure probability $\delta/2$. We use Lemma~\ref{lem:appendix_discovery_effect_error} to bound the sum of the remaining two terms with the same failure probability. By a union bound, both inequalities hold with probability at least $1-\delta$. Note that this step does not require the two events to be independent. Finally, we substitute these bounds into Eq.~\eqref{eq:appendix_alignment_triangle} to obtain
\begin{flalign}
    &R_{\mathrm{GT}}(\boldsymbol{\theta}_{\mathrm S};\rho) \le\mathcal L_{\mathrm{RCD}}(\boldsymbol{\theta}_{\mathrm S};\rho) && \\
    &\mathord{+}2(\overline Z_{\mathrm T}\!+\!\overline Z_{\mathrm S}) \sqrt{\tfrac{\log(2/\delta)}{2N}} +\tfrac{4}{\delta}\bigl( \overline Z_{\mathrm T}\pi_{\mathrm T} +\overline Z_{\mathrm S}\pi_{\mathrm S}\bigr), &&\notag
\end{flalign}
which is Eq.~\eqref{eq:ground_truth_alignment_bound}.
This completes the proof.
\end{proof}

\section{Detailed Experimental Setup}

\label{sec:detailed_experimental_setup_appendix}

In this section, we provide further details on the datasets, training procedures, and evaluation protocols used in our experiments.

\subsection{Dataset Description}

We provide detailed descriptions of the datasets used for distillation and evaluation below.

\begin{itemize}[leftmargin=*]
    \item \textbf{MetaMathQA (mathematical reasoning).} MetaMathQA~\citep{MetaMathQA} contains approximately 395K mathematical query--response pairs. It is constructed by bootstrapping existing mathematical problems from multiple perspectives, including forward reasoning, backward reasoning, and question rephrasing. We randomly select 50K valid pairs to form the fixed distillation set.

    \item \textbf{GSM8K (mathematical reasoning).} GSM8K~\citep{GSM8K} comprises approximately 8.5K linguistically diverse grade-school word problems, each of which typically requires multiple reasoning steps involving elementary arithmetic. We evaluate all distilled models on its complete test split of 1,319 problems.

    \item \textbf{MATH (mathematical reasoning).} MATH~\citep{MATH} contains 12.5K competition-level mathematical problems covering seven subjects and five difficulty levels. Each problem is accompanied by a step-by-step solution. We use the complete test split of 5,000 problems for evaluation.

    \item \textbf{WizardCoder (code generation).} The WizardCoder corpus~\citep{Wizardcoder} is constructed by applying Evol-Instruct~\citep{Evol_Instruct} to Code Alpaca, progressively increasing instruction complexity by adding constraints, deepening reasoning requirements, and imposing efficiency requirements. The resulting corpus contains approximately 78K evolved code instruction--response pairs. After removing invalid examples, we randomly select approximately 50K pairs as the fixed distillation set.

    \item \textbf{HumanEval and HumanEval+ (code generation).} HumanEval~\citep{HumanEval} contains 164 hand-written Python programming problems. Each problem specifies a function through its signature and docstring and is paired with hidden unit tests for functional-correctness evaluation. HumanEval+ retains the same problems while substantially extending their test suites. We evaluate on all 164 problems and report both HumanEval and HumanEval+ results following the EvalPlus protocol~\citep{EvalPlus}.

    \item \textbf{MBPP and MBPP+ (code generation).} Mostly Basic Python Problems (MBPP)~\citep{HumanEval_and_MBPP} contains approximately 1,000 crowd-sourced Python problems designed for entry-level programmers. Each problem provides a natural-language task description, a reference solution, and three test cases. MBPP+ supplements the original problems with more comprehensive tests; we report both MBPP and MBPP+ results under the EvalPlus protocol~\citep{EvalPlus}.
\end{itemize}

\subsection{Details for Training and Evaluation}
\label{app:training_evaluation_details}

\paragraph{Training details.}
Unless otherwise specified, we follow the experimental setup of \mbox{DistiLLM-2}~\citep{DistiLLM_v2}. In detail, we truncate each training sequence, including the prompt and response, to at most 1,024 tokens and compute the training loss only on response tokens. We use Low-Rank Adaptation (LoRA)~\citep{LoRA} with rank 16, scaling parameter 128, and dropout 0.05 for the query, key, value, and output projections in each attention layer and the gate, up, and down projections in each MLP layer. In each experiment, the student model is trained for $E_{\mathrm{tr}}=2$ epochs in bfloat16 precision via the AdamW optimizer with a learning rate of $5\times10^{-5}$ and zero weight decay. We employ a cosine learning-rate schedule with a warmup ratio of 0.1. We adjust the per-device batch size and the number of gradient accumulation steps to meet the memory requirements of each method while keeping the effective batch size at 128. Distillation training is performed on four NVIDIA RTX PRO 6000 Blackwell Server Edition GPUs. The SFT baseline method uses the full task-specific corpora rather than the 50K distillation subsets. Specifically, the mathematical reasoning models are fine-tuned on the full MetaMathQA corpus for one epoch with a maximum sequence length of 2,048 and a learning rate of $2\times10^{-5}$. Additionally, the SFT models for code generation are fine-tuned on the full WizardCoder corpus for two epochs with a maximum sequence length of 2,048 and a learning rate of $5\times10^{-6}$.

\begin{table*}[!t]
    \centering

    \fontsize{9.5}{11.5}\selectfont
    \setlength{\tabcolsep}{3pt}
    \begin{tabular*}{\textwidth}{@{\extracolsep{\fill}}>{\raggedright\arraybackslash}p{6cm}>{\raggedright\arraybackslash}p{\dimexpr\linewidth-6cm-2\tabcolsep\relax}@{}}
        \toprule
        \textbf{Method} & \textbf{Hyperparameters} \\
        \midrule
        SFT & -- \\
        Naive KD~\citep{knowledge_distillation_hinton} & KD temperature $\tau=1$; CE/KD loss weights $\lambda_{\mathrm{CE}}=\lambda_{\mathrm{KD}}=1$ \\
        SeqKD~\citep{kim-rush-2016-sequence} & -- \\
        ABKD~\citep{ABKD} & parameters for $\alpha$-$\beta$-divergence $(\alpha,\beta)=(0.2,0.7)$ \\
        ResidualKD~\citep{ResidualKD} & residual-loss coefficient $\lambda=0.5$; alignment-space dimension $d_A=64$; projector pre-training $=10$ epochs; projector learning rate $=10^{-3}$; projector weight decay $=10^{-4}$ \\
        Causal Distillation~\citep{Causal_Distillation_baseline} & KD temperature $\tau=1$; CE/KD/causal loss weights $\lambda_{\mathrm{CE}}=\lambda_{\mathrm{KD}}=\lambda_{\mathrm{causal}}=1$; alignment scope $=$ all layers; ratio of intervention tokens $=0.3$ \\
        Circuit Distillation~\citep{Circuit_Distillation} & KD temperature $\tau=1$; CE/KD/CKA loss weights $\lambda_{\mathrm{CE}}=\lambda_{\mathrm{KD}}=\lambda_{\mathrm{CKA}}=1$; number of functional-mapping examples $=200$; mapping batch size $=16$ \\
        CSM~\citep{CSM} & CSD weighting functions $(w_1,w_2)=(p_{\mathrm T},p_{\mathrm S})$; KD temperature $\tau=1$; CE/KD/CSD loss weights $\lambda_{\mathrm{CE}}=\lambda_{\mathrm{KD}}=\lambda_{\mathrm{CSD}}=1$ \\
        AMiD~\citep{AMiD} & mixture-geometry parameter $\alpha=-3$ for Qwen2-Math and $-5$ otherwise; mixing coefficient $\lambda=0.1$; parameters for $\alpha$-$\beta$-divergence $(\alpha_{\mathrm{AB}},\beta_{\mathrm{AB}})=(0.2,0.7)$ \\
        ULD~\citep{ULD_baseline} & model temperatures $\tau_{\mathrm T}=\tau_{\mathrm S}=1$; ULD distillation factor $\lambda=1.5$ \\
        \bottomrule
    \end{tabular*}
    \caption{Hyperparameters adopted in our experiments for the baseline methods. A dash indicates that no additional hyperparameters are introduced.}
    \label{tab:baseline_hyperparameters}
\end{table*}

For all the baseline methods, we follow the recommended settings in the corresponding papers and released implementations. The hyperparameters adopted for these methods are summarized in Tab.~\ref{tab:baseline_hyperparameters}. These settings are shared across the four model pairs. Moreover, the parameters that are not listed in the table follow the common training configuration described above. Following standard KD practice~\citep{knowledge_distillation_hinton,kim-rush-2016-sequence}, Naive KD and Naive KD + RCD use $\mathcal{L}_{\mathrm{base}}=\mathcal{L}_{\mathrm{CE}}+\mathcal{L}_{\mathrm{KD}}$, where $\mathcal{L}_{\mathrm{CE}}$ is the cross-entropy loss and $\mathcal{L}_{\mathrm{KD}}$ is defined in Eq.~\eqref{eq:naive_kd_loss}.

For the two variants of our method (namely, Naive KD + RCD and ABKD + RCD), we compute the base KD loss on the response tokens with a maximum sequence length of 1,024. We use a batch-level token budget of $K_H=96$ and select the response positions with the highest predictive entropy under $\mathcal{F}_{\mathrm T}$. At each selected position, we compute and align circuit effects only over the 10 vocabulary items assigned the highest probabilities by $\mathcal{F}_{\mathrm T}$, as low-probability tokens are unlikely to be generated next, and thus including them in the RCD loss may introduce irrelevant training signals. The RCD variants built on ABKD use $(\alpha,\beta)=(0.2,0.7)$, which is also adopted by the ABKD method in Tab.~\ref{tab:baseline_hyperparameters}.
For circuit discovery, we use $n=1{,}000$ example pairs per mode and $m=5$ interpolation points.
Additionally, for each teacher--student pair and each RCD variant, we evaluate the final checkpoint of each candidate configuration on a task-specific held-out validation set of 200 examples drawn from MetaMathQA for mathematical reasoning or WizardCoder for code generation. Each validation set is disjoint from the corresponding distillation training set. We select the configuration with the highest pass@1 accuracy for mathematical reasoning. Moreover, for code generation, we select the configuration with the lowest validation cross-entropy loss on reference response tokens. Tab.~\ref{tab:rcd_hyperparameters} reports the hyperparameter configurations selected by the validation procedure, where $K_{\mathrm{eg}}$, $\rho$, and $\lambda_{\mathrm{RCD}}$ follow the definitions in Sec.~\ref{sec:circuit_discovery} and Sec.~\ref{sec:effect_alignment}. 

\begin{table*}[!t]
    \centering

    \footnotesize
    \setlength{\tabcolsep}{3pt}
    \begin{tabular*}{\textwidth}{@{\extracolsep{\fill}}llccc@{}}
        \toprule
        \textbf{Model pair} & $\boldsymbol{\mathcal{L}_{\mathrm{base}}}$ & $\boldsymbol{K_{\mathrm{eg}}}$ & $\boldsymbol{\rho}$ & $\boldsymbol{\lambda_{\mathrm{RCD}}}$ \\
        \midrule
        \multirow{2}{*}{Qwen2.5-Math-7B-Instruct $\rightarrow$ Qwen2.5-Math-1.5B} & Naive KD & $500$ & $0.2$ & $15$ \\
        & ABKD & $500$ & $0.2$ & $0.2$ \\
        \addlinespace[1pt]
        \multirow{2}{*}{Qwen2-Math-7B-Instruct $\rightarrow$ Qwen2-Math-1.5B} & Naive KD & $500$ & $1.0$ & $0.3$ \\
        & ABKD & $500$ & $1.0$ & $0.05$ \\
        \addlinespace[1pt]
        \multirow{2}{*}{Qwen2.5-Coder-7B-Instruct $\rightarrow$ Qwen2.5-Coder-1.5B} & Naive KD & $200$ & $0.8$ & $0.02$ \\
        & ABKD & $500$ & $1.0$ & $0.015$ \\
        \addlinespace[1pt]
        \multirow{2}{*}{DeepSeek-Coder-6.7B-Instruct $\rightarrow$ DeepSeek-Coder-1.3B} & Naive KD & $200$ & $1.0$ & $0.02$ \\
        & ABKD & $800$ & $0.8$ & $0.02$ \\
        \bottomrule
    \end{tabular*}
    \caption{Hyperparameters adopted for the proposed RCD variants, \textit{i.e.}, Naive KD + RCD and ABKD + RCD.}
    \label{tab:rcd_hyperparameters}
\end{table*}

\paragraph{Evaluation details.}
We first merge each LoRA adapter into its initial checkpoint and perform generation with vLLM in bfloat16 precision on a single GPU. For mathematical reasoning, we use the official Qwen chain-of-thought chat template\footnote{\url{https://github.com/QwenLM/Qwen2.5-Math}}, whose system instruction asks the model to reason step by step and place its final answer within \verb|\boxed{}|. We use greedy decoding with temperature 0 and top-$p=1$, generating one response per problem with at most 512 new tokens for GSM8K and 1,024 for MATH. For GSM8K, we extract the final numerical answer from the boxed expression or final-answer marker and compare it with the reference answer after removing formatting differences such as commas. For MATH, we extract the final boxed expression and determine correctness after LaTeX normalization, numerical comparison, and symbolic-equivalence checking. For code generation, we use the direct-completion prompts provided by EvalPlus~\citep{EvalPlus} and greedily generate one completion per problem with at most 1,024 new tokens. EvalPlus executes the generated programs against the base and augmented test suites for all 164 HumanEval and 378 sanitized MBPP problems. We report pass@1 accuracy on HumanEval, HumanEval+, MBPP, and MBPP+, where a completion is counted as correct only if it passes all the corresponding tests. For the main experiments, we report the mean and standard deviation over three random seeds for each distillation method. For each seed, we compute the arithmetic mean of the accuracies across the evaluation benchmarks for each model pair. The Avg. column reports the mean and standard deviation of these per-seed averages across the three seeds.

\pagebreak[0]
\section{Additional Experiments and Analyses}
\label{sec:ablation_in_appendix}

\begin{figure*}[!t]
    \begin{minipage}[t]{0.315\textwidth}
        \vspace{0pt}
        \centering
        \includegraphics[width=\linewidth]{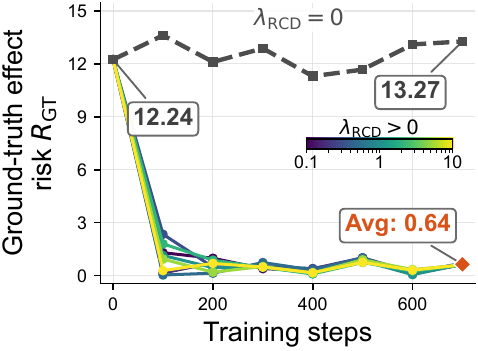}
        \caption{Effect alignment risk during training.}
        \label{fig:effect_alignment_dynamics}
    \end{minipage}\hfill
    \begin{minipage}[t]{0.665\textwidth}
        \vspace{0pt}
        \centering
        \includegraphics[width=\linewidth]{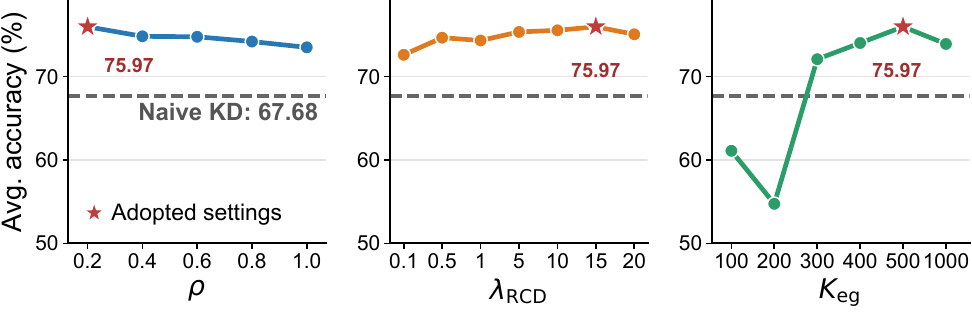}
        \caption{Sensitivity of Naive KD + RCD to $\rho$, $\lambda_{\mathrm{RCD}}$, and $K_{\mathrm{eg}}$ on the Qwen2.5-Math series. The dashed line denotes the Naive KD method, and the red stars indicate the adopted settings.}
        \label{fig:parameter_sensitivity}
    \end{minipage}
\end{figure*}

\paragraph{Justification of theoretical results.} To empirically examine Theorem~\ref{thm:ground_truth_alignment}, we evaluate the effect alignment risk of discovered circuits on a held-out dataset. This alignment risk is a surrogate for the ground-truth alignment risk $R_{\mathrm{GT}}$ in Eq.~\eqref{eq:ground_truth_alignment_bound}. Fig.~\ref{fig:effect_alignment_dynamics} presents the risk dynamics during training and reveals that RCD reduces the risk from 12.24 to 0.64 on average, whereas the risk under Naive KD ends at 13.27. This contrast suggests that output-level alignment alone may be insufficient to match the predictive effects of the two circuits.
\par

\begin{table*}[!t]
    \centering

    \footnotesize
    \setlength{\tabcolsep}{2pt}
    \begin{tabular*}{\textwidth}{@{\extracolsep{\fill}}lccc@{}}
        \toprule
        \multirow{2.5}{*}{\textbf{Method}} & \multicolumn{3}{c}{\textbf{Qwen2-Math-7B-Instruct $\rightarrow$ Qwen2-Math-1.5B}} \\
        \cmidrule(lr){2-4}
        & \textbf{GSM8K} & \textbf{MATH} & \textbf{Avg.} \\
        \midrule
        $\mathcal{F}_{\mathrm T}$ & 87.95 & 70.70 & 79.32 \\
        $\mathcal{F}_{\mathrm S}$ & 31.69 & 20.48 & 26.09 \\
        \midrule
        \multicolumn{4}{l}{\emph{Fixed responses and SGOs}} \\
        \methodcite{DistiLLM-2}{DistiLLM_v2} & \bestvalue{79.15} & 55.56 & 67.36 \\
        \mbox{DistiLLM-2} + RCD & 79.00 & \bestvalue{56.48} & \bestvalue{67.74} \\
        \bottomrule
    \end{tabular*}
    \par\vspace{5pt}
    \footnotesize
    \begin{tabular*}{\textwidth}{@{\extracolsep{\fill}}lccccc@{}}
        \toprule
        \multirow{2.5}{*}{\textbf{Method}} & \multicolumn{5}{c}{\textbf{DeepSeek-Coder-6.7B-Instruct $\rightarrow$ DeepSeek-Coder-1.3B}} \\
        \cmidrule(lr){2-6}
        & \textbf{HumanEval} & \textbf{HumanEval+} & \textbf{MBPP} & \textbf{MBPP+} & \textbf{Avg.} \\
        \midrule
        $\mathcal{F}_{\mathrm T}$ & 71.34 & 62.20 & 77.78 & 67.46 & 69.69 \\
        $\mathcal{F}_{\mathrm S}$ & 32.93 & 26.83 & 57.41 & 48.15 & 41.33 \\
        \midrule
        \multicolumn{6}{l}{\emph{Fixed responses and SGOs}} \\
        \methodcite{DistiLLM-2}{DistiLLM_v2} & 37.80 & 32.32 & \bestvalue{60.85} & 48.94 & 44.98 \\
        \mbox{DistiLLM-2} + RCD & \bestvalue{38.41} & \bestvalue{32.93} & 60.32 & \bestvalue{49.47} & \bestvalue{45.28} \\
        \midrule
        \multicolumn{6}{l}{\emph{Fixed responses only}} \\
        ABKD + RCD & 38.41 & 31.71 & 62.96 & 52.12 & 46.30 \\
        \bottomrule
    \end{tabular*}
    \caption{Comparison with \mbox{DistiLLM-2} on mathematical reasoning and code generation. We report the pass@1 accuracy (\%), and within each SGO block, the better result in each column is shown in \textbf{bold}.}
    \label{tab:sgo_comparison}
\end{table*}

\paragraph{Parametric sensitivity.}
Fig.~\ref{fig:parameter_sensitivity} examines the sensitivity of RCD to the hyperparameters $\rho$, $\lambda_{\mathrm{RCD}}$, and $K_{\mathrm{eg}}$ on the Qwen2.5-Math series. Overall, RCD is robust to the choices of $\rho$ and $\lambda_{\mathrm{RCD}}$ because it maintains strong performance over the broad ranges $\rho\in[0.2,1.0]$ and $\lambda_{\mathrm{RCD}}\in[0.1,20]$. Moreover, the performance of RCD remains stable once $K_{\mathrm{eg}}$ exceeds 300, with only minor performance variations for $K_{\mathrm{eg}}\in[400,1000]$. Notably, $K_{\mathrm{eg}}=500$ attains the highest average accuracy of 75.97\%. These results demonstrate that RCD does not require delicate hyperparameter tuning.

\paragraph{Performance in alleviating the capacity gap.} We distill four Qwen3 teachers (1.7B, 4B, 8B, and 14B) into a
Qwen3-0.6B-Base student for mathematical reasoning. As shown in Tab.~\ref{tab:capacity_gap}, the accuracy of student model under Naive KD+RCD increases steadily with various sizes of teacher models, reaching 51.90\% when the size of teacher model is 14B. Moreover, RCD achieves the largest performance gain over Naive KD with the 8B teacher. 

\begin{table}[!t]
    \centering
    \footnotesize
    \setlength{\tabcolsep}{3pt}
    \begin{tabular*}{\columnwidth}{@{\extracolsep{\fill}}lcccc@{}}
        \toprule
        & \multicolumn{4}{c}{\textbf{Qwen3 teacher size}} \\
        \cmidrule(lr){2-5}
        \textbf{Method} & \textbf{1.7B} & \textbf{4B} & \textbf{8B} & \textbf{14B} \\
        \midrule
        $\mathcal{F}_{\mathrm T}$ & 72.35 & 81.15 & 81.30 & 83.71 \\
        \midrule
        Naive KD & 46.03 & 47.63 & 46.87 & 49.32 \\
        Naive KD + RCD & \textbf{47.00} & \textbf{50.91} & \textbf{51.28} & \textbf{51.90} \\
        $\Delta$ (pp) & $+0.97$ & $+3.28$ & $+4.41$ & $+2.58$ \\
        \bottomrule
    \end{tabular*}
    \caption{Performance of the Qwen3-0.6B-Base with varying teacher models. The last line shows the improvement of RCD over Naive KD.}
    \label{tab:capacity_gap}
\end{table}

\paragraph{Comparison with methods that use Student-Generated Outputs (SGOs).}
To assess whether RCD also improves distillation with student-generated outputs, we integrate it into \mbox{DistiLLM-2}~\citep{DistiLLM_v2}, which is commonly adopted as a baseline method for distillation with student-generated outputs. In our experiments, the tasks considered are mathematical reasoning and code generation. For each query, we compute the RCD losses on the fixed training response and the student-generated output, denoted by $\mathcal{L}_{\mathrm{RCD}}^{\mathrm{fix}}$ and $\mathcal{L}_{\mathrm{RCD}}^{\mathrm{SGO}}$, respectively. Let $w_{\mathrm{fix}}$ and $w_{\mathrm{SGO}}$ denote the weights assigned to the corresponding distillation losses in \mbox{DistiLLM-2}. We use the same weights to construct the combined objective $\mathcal{L}=\mathcal{L}_{\mathrm{D2}}+\lambda_{\mathrm{RCD}}(w_{\mathrm{fix}}\mathcal{L}_{\mathrm{RCD}}^{\mathrm{fix}}+w_{\mathrm{SGO}}\mathcal{L}_{\mathrm{RCD}}^{\mathrm{SGO}})$, where $\mathcal{L}_{\mathrm{D2}}$ is the original objective of \mbox{DistiLLM-2}. Empirically, we set $(K_{\mathrm{eg}}, \rho,\lambda_{\mathrm{RCD}})=(200, 0.2, 0.2)$ for the Qwen2-Math model series and $(K_{\mathrm{eg}}, \rho,\lambda_{\mathrm{RCD}})=(200, 0.5,0.03)$ for the DeepSeek-Coder model series.

The experimental results are provided in Tab.~\ref{tab:sgo_comparison}, which shows that \mbox{DistiLLM-2} + RCD achieves the highest average accuracy in both settings among the compared methods that use SGOs. Specifically, RCD improves the average accuracy of \mbox{DistiLLM-2} from 67.36\% to 67.74\% for mathematical reasoning and from 44.98\% to 45.28\% for code generation. These results demonstrate that RCD also benefits distillation with student-generated outputs. For code generation, ABKD + RCD trained only on fixed data achieves a higher average accuracy of 46.30\%. It outperforms both \mbox{DistiLLM-2} and \mbox{DistiLLM-2} + RCD, which use fixed responses together with SGOs.

\begin{figure}[!t]
    \centering
    \includegraphics[width=\linewidth]{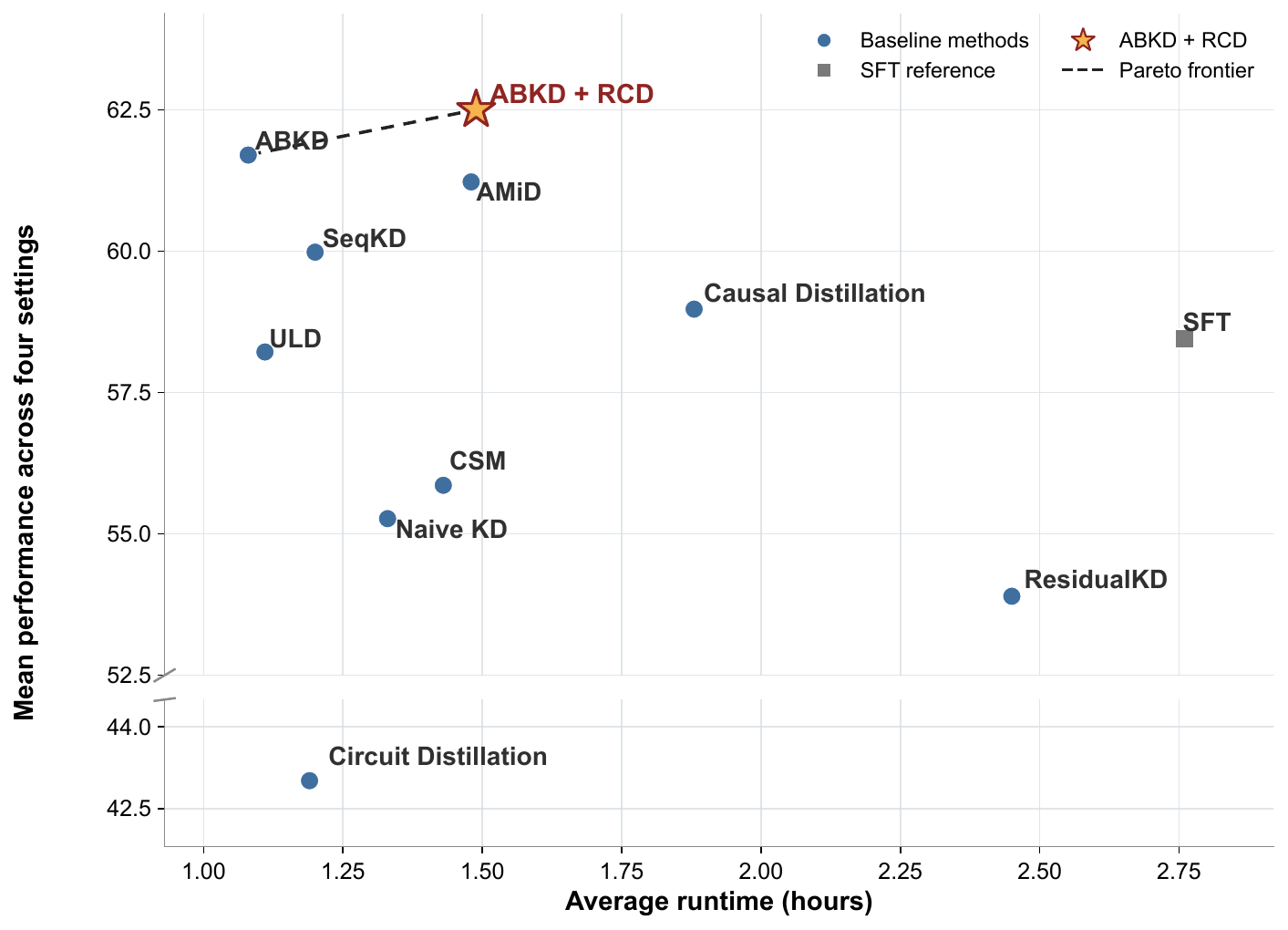}
    \caption{Performance-runtime trade-off averaged across the four model configurations. The star denotes ABKD + RCD, and the dashed line denotes the empirical Pareto frontier.}
    \label{fig:performance_runtime_tradeoff}
\end{figure}

\FloatBarrier
\paragraph{Runtime analysis.} The proposed RCD requires one additional forward pass through each model to measure the logit variations induced by attenuating the reasoning circuit. Despite this additional computation, the computational overhead of our RCD remains competitive with that of baseline methods. Fig.~\ref{fig:performance_runtime_tradeoff} compares the performance and runtime for all methods, both averaged across the four teacher--student model pairs. In this figure, we can observe that ABKD + RCD achieves the highest overall performance of 62.50 with an average runtime of 1.49 hours, substantially shorter than the runtimes of Causal Distillation (1.88 hours), ResidualKD (2.45 hours), and SFT (2.76 hours). It therefore lies on the empirical Pareto frontier and offers a favorable trade-off between performance and runtime.

Notably, the reported runtime for our method excludes the time spent on circuit discovery. For a fixed task and discovery configuration, the circuit characterizes the pre-trained teacher's capabilities and can be reused across distillation runs because the parameters of the teacher model remain fixed. For each model, circuit discovery is performed on a single NVIDIA RTX PRO 6000 Blackwell GPU. In detail, for the Qwen2.5-Math model series, circuit discovery across all three modes took about 17\,min for the 1.5B model and 1\,h\,14\,min for the 7B model.

\end{document}

%% file: math_commands.tex
\usepackage{amsmath,amsfonts,bm}

\def\eqref#1{equation~\ref{#1}}

\def\1{\bm{1}}

\DeclareMathAlphabet{\mathsfit}{\encodingdefault}{\sfdefault}{m}{sl}
\SetMathAlphabet{\mathsfit}{bold}{\encodingdefault}{\sfdefault}{bx}{n}

